\ifdefined\XeTeXversion\else\pdfoutput=1\fi
\documentclass{article}
\usepackage[OT1]{fontenc}
\usepackage{amsmath,amssymb,array,booktabs,dblfloatfix,float,graphicx,microtype,multirow,placeins,xcolor,xspace,hyperref}
\usepackage{xurl}
\usepackage[accepted]{mlsys2025}
\hypersetup{pdfsubject={Large language model compression}}
\makeatletter
\renewcommand{\Notice@String}{Copyright \textcopyright{} 2026 AMD.}
\makeatother

\newcommand{\systemfull}{\textsc{Agentic Compression Optimizer}\xspace}
\newcommand{\system}{\textsc{ACO}\xspace}
\mlsystitlerunning{Agentic Compression Optimization}

\begin{document}
\raggedbottom
\twocolumn[
\mlsystitle{Agentic Optimization for Hardware-Aware Large Language Model Compression}

\begin{mlsysauthorlist}
\mlsysauthor{Yingbing Huang}{uiuc}
\mlsysauthor{Tharun Adithya Srikrishnan}{amd}
\mlsysauthor{Steven K. Reinhardt}{amd}
\mlsysauthor{Deming Chen}{uiuc}
\end{mlsysauthorlist}

\mlsysaffiliation{uiuc}{Department of Electrical and Computer Engineering, University of Illinois Urbana-Champaign}
\mlsysaffiliation{amd}{Advanced Micro Devices, Inc}

\mlsyscorrespondingauthor{Yingbing Huang}{yh21@illinois.edu}

\mlsyskeywords{large language model inference, compression, agentic optimization, sparse attention, multi-objective search}
\vskip 0.3in
\begin{abstract}
Large language model (LLM) compression policies can combine weight
quantization, low-rank key-value (KV) representations, and sparse attention. These choices affect both model quality and inference efficiency, with trade-offs that vary across models, workloads, and deployment objectives. We present \systemfull (\system) for joint weight and attention compression. \system uses LLM guidance to decide where to search next based on measured feedback, then deterministically selects a compression policy that satisfies the compatibility constraints. Because the planner chooses directions rather than configuration values, its actions do not grow with the search space. To support different compression methods and workloads, we encode their available settings, compatibility constraints, and evaluation backends in a shared registry. As a case study, we combine weight quantization and low-rank KV compression with BLASST sparse attention.

We evaluate \system against exhaustively measured oracles for Qwen3-8B, Llama-3-8B, and GPT-OSS-20B at 8K and 32K, charging every method only for distinct policy evaluations. In the primary Qwen3-8B study, \system recovers all four Pareto-optimal policies in every run, using 19\% of the GPU time needed to measure the full domain. Across five model and context settings, it finds more feasible and near-optimal policies than multi-objective Bayesian optimization (MOTPE) and LLM optimization by prompting (OPRO). Evaluating four policies per LLM call reduces planner calls and tokens by 75\% without reducing recovery. For GPT-OSS-20B at 32K, the selected policy reduces prefill latency by 29.9\% while satisfying the held-out accuracy constraint.
\end{abstract}
]
\printAffiliationsAndNotice{}

\section{Introduction}
Serving a large language model (LLM) is limited by memory and computation.
An 8B-parameter model stored in FP16 needs 16~GB for its weights, and at a
32K-token context, its key-value (KV) cache adds about 5~GB while the cost
of attention during prefill grows quadratically with the prompt length.
Compression methods target these costs separately. Weight quantization
methods such as GPTQ, AWQ, and SmoothQuant store weights in 8 or 4
bits~\cite{frantar2023gptq,lin2024awq,xiao2023smoothquant}, which reduces
memory and memory traffic. KV-cache methods evict
tokens~\cite{zhang2023h2o,xiao2024streamingllm}, quantize the
cache~\cite{liu2024kivi}, or project it to a lower rank~\cite{chang2025palu},
which reduces the memory held during generation. Sparse attention methods
such as MInference and BLASST skip parts of the attention
computation~\cite{jiang2024minference,yuan2025blasst}, which reduces prefill
latency but not memory. No single method addresses all three costs, so
deployments combine them.

Combining compression methods is not additive. Prior work that joins
weight sparsity and quantization shows that their errors interact: the order
and degree of each change how much accuracy the other
loses~\cite{frantar2022obc,guo2024jsq,harma2025interplay}. These methods
combine techniques within the weights and choose settings by layer-wise
reconstruction error. A deployment must also choose across method families,
decide which layers to compress, and decide whether to apply attention
sparsity during prefill, decode, or both. The resulting policy is judged by
end-to-end accuracy and by latency and memory measured on the target
hardware.

Our measurements on AMD Instinct\texttrademark{} MI350X GPUs show why this
choice is hard. Even with one sparsity method, three weight precisions, three
low-rank KV settings, and 37 attention-sparsity options give 333 policies, and
measuring all of them for one model and context took 768 GPU-hours. The
effects do not compose simply: low-rank KV compression saves memory without
speeding up prefill, and the tile-skip rate BLASST achieves can differ from
the requested sparsity (Figure~\ref{fig:pareto}b). The best policy also
changes with the deployment: minimizing memory or maximizing accuracy under
a memory limit selects different policies for Qwen3-8B at 32K and 8K and for
Llama-3-8B at 8K (Table~\ref{tab:motivation}). Reusing the best shared
recipe across these three settings costs 27.2\% more memory on average than
choosing per setting. Each deployment therefore needs its own search, and
each evaluation is expensive.

Existing search methods leave useful information unused. Grid and random
search ignore earlier results. Multi-objective optimizers such as the Bayesian
MOTPE~\cite{ozaki2020motpe} and the evolutionary NSGA-II~\cite{deb2002nsga2}
learn from earlier results but treat each choice as an anonymous parameter;
they cannot use the fact that an accuracy violation calls for less sparsity
or that low-rank KV compression saves memory but not latency. LLM optimizers
such as OPRO~\cite{yang2024opro} can reason about these meanings, but they
generate complete configurations; in our primary study, OPRO repeated 40\%
of its proposals.

We introduce \systemfull (\system), which splits each search step in two.
An LLM planner reads the measured results and decides what kind of step to
take: explore untested combinations, refine a promising region, or repair an
accuracy violation by compressing less. A deterministic resolver then picks
the exact policies for that step from the untested, compatible ones. The
LLM contributes judgment about the measurements; the resolver guarantees
that every evaluated policy is valid and new. Because the planner chooses
directions rather than configuration values, its actions do not depend on
the size of the domain, so the approach extends from the 111- and 333-policy
domains evaluated here to layer-level domains with tens of thousands of
policies.

\system is not tied to a particular compression method. Each method is
described in a shared registry by its settings, compatibility rules,
calibration requirements, and execution backend, and the planner and
resolver operate on that description. The implementation registers weight
quantization, low-rank KV projection, and three sparse attention methods:
BLASST, score-based top-$k$ attention, and position-based token dropping.
We study one combination in depth: weight quantization and low-rank KV
compression with BLASST sparse attention, searched over compression
settings, inference stage, and layer placement. BLASST is a demanding case
because its effect depends on the stage, layers, and target together. We
evaluate it on Qwen3-8B, Llama-3-8B, and GPT-OSS-20B, covering full-attention
and hybrid-attention architectures.

We make three contributions:
\begin{itemize}
    \item We introduce an adaptive framework for joint weight and attention compression that separates LLM search planning from deterministic policy selection. Measured feedback guides the planner's phase and intent, while the resolver constructs compatible compression configurations. The planner's action space is independent of the domain size, and new compression methods enter through a shared registry.

    \item We isolate the roles of LLM planning and policy construction. With the same resolver, LLM planning recovers more of the primary frontier than fixed rules and measures more near-optimal policies than randomized planning. Planning phase and intent instead of exact configurations makes every planner action valid and requires fewer LLM calls than direct policy generation.

    \item We evaluate search against exhaustive measured oracles in five settings, charging every method only for distinct evaluations. \system recovers the complete primary frontier in every run, finds more feasible and near-optimal policies than MOTPE and OPRO in every setting, and keeps 99\% frontier recovery when the validation set is resampled.
\end{itemize}

\section{Background and Motivation}
\subsection{Compression Policies}
A compression policy specifies weight precision, low-rank KV settings,
attention sparsity, and the inference stages and layers where sparsity
is applied. Together, these choices determine the policy's quality,
latency, and memory use, and each must be measured.

\begin{figure*}[!t]
\centering
\includegraphics[width=0.9\textwidth]{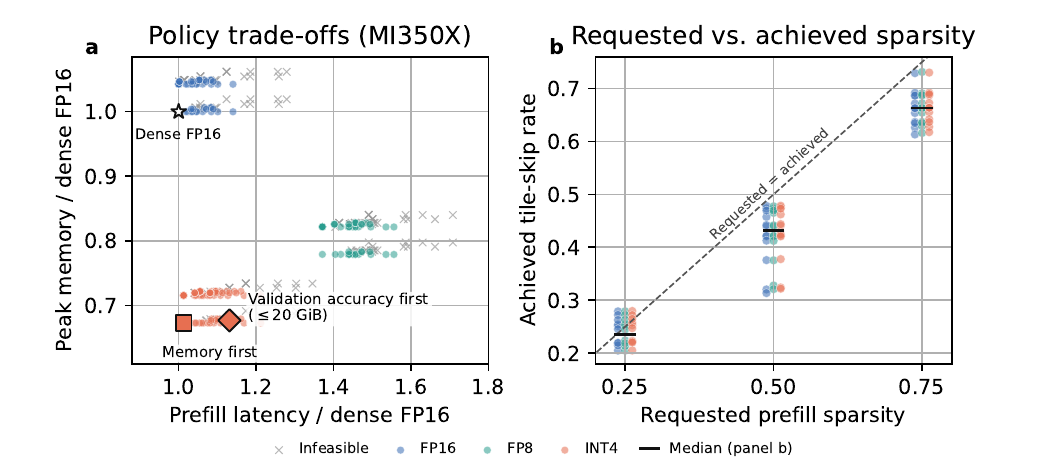}
\vspace{-5pt}
\caption{Measured policies and BLASST sparsity on MI350X.
(a) Prefill latency and peak memory of the 333 policies for Qwen3-8B at 32K,
relative to dense FP16 (star); lower is better. Color shows weight precision,
and gray crosses exceed the 10\% accuracy-loss limit. The square marks the
lowest-memory policy and the diamond the most accurate policy under 20~GiB.
(b) Achieved tile-skip rate versus requested BLASST prefill sparsity. Black
bars show medians, and the dashed line marks requested = achieved.}
\label{fig:pareto}
\end{figure*}

Figure~\ref{fig:pareto}a shows these trade-offs for Qwen3-8B at 32K. Weight
precision largely determines memory, and 148 of the 333 policies exceed the
accuracy limit.
Figure~\ref{fig:pareto}b shows that BLASST often skips fewer attention tiles
than requested, so achieved sparsity must be measured, not assumed.

\subsection{Trade-offs Across Deployment Settings}
The preferred policy depends on both the deployment objective and the
model and workload. Table~\ref{tab:motivation} compares policies selected to minimize prefill latency, minimize peak memory, or maximize validation accuracy under a memory limit. Comparing Qwen3-8B at 32K and 8K reveals the effect of context length, while comparing Qwen3-8B and Llama-3-8B at 8K reveals differences between models.

\begin{table*}[!b]
\centering\footnotesize
\caption{Compression policies selected from the measured oracles for three
deployment objectives on MI350X. All selections satisfy the validation
accuracy-loss limit of 10\%. Bold outcomes are relative to dense FP16 for the same
model and context: latency and memory ratios are lower-is-better, while
percentage changes are relative. LR denotes the fraction of KV rank removed;
BLASST percentages denote requested sparsity. ``Combined'' applies sparsity
during both prefill and decode; all, early, middle, and late indicate layer
placement. The last column counts distinct policies across the three scenarios.
$^\dagger$Selected and measured with an optimized BLASST prefill kernel.}
\label{tab:motivation}
\setlength{\tabcolsep}{4pt}
\renewcommand{\arraystretch}{1.15}
\begin{tabular}{@{}lcccc@{}}
\toprule
Objective & Qwen3-8B, 32K & Qwen3-8B, 8K & Llama-3-8B, 8K & \shortstack{Distinct policies\\across settings} \\
\midrule
Latency first &
  \shortstack{FP16; LR 0\% \\ BLASST prefill 75\%; all \\ \textbf{0.822$\times$ latency}$^\dagger$} &
  \shortstack{FP16; LR 0\% \\ BLASST prefill 75\%; all \\ \textbf{0.888$\times$ latency}} &
  \shortstack{FP16; LR 0\% \\ BLASST prefill 75\%; all \\ \textbf{0.950$\times$ latency}} &
  1 \\
\midrule
Memory first &
  \shortstack{INT4; LR 0\% \\ Dense attention \\ \textbf{0.673$\times$ memory}} &
  \shortstack{INT4; LR 25\% \\ BLASST prefill 25\%; early \\ \textbf{0.500$\times$ memory}} &
  \shortstack{INT4; LR 0\% \\ BLASST prefill 75\%; all \\ \textbf{0.491$\times$ memory}} &
  3 \\
\midrule
\shortstack[l]{Validation\\accuracy first\\Memory $\leq 20$ GiB} &
  \shortstack{INT4; LR 50\% \\ BLASST prefill 50\%; late \\ \textbf{+13.2\% rel. accuracy} \\ \textbf{$-32.3$\% memory}} &
  \shortstack{FP16; LR 25\% \\ BLASST prefill 50\%; early \\ \textbf{+5.7\% rel. accuracy}} &
  \shortstack{INT4; LR 0\% \\ BLASST combined 75\%; middle \\ \textbf{+29.0\% rel. accuracy}} &
  3 \\
\bottomrule
\end{tabular}
\end{table*}

The latency-oriented objective selects the same policy across these
settings, but the memory- and quality-oriented objectives select
different combinations of precision, rank, sparsity, and layer placement. A policy that works well for one deployment objective may therefore be less suitable when the objective, model, or context length changes.

Using one compression recipe across all three settings also limits
the achievable memory savings. Among recipes that satisfy the accuracy
constraint in every setting, the best shared recipe uses 27.2\% more
memory on average than the minimum-memory policies selected separately
for each setting. For the quality-oriented objective, no single recipe
satisfies both the accuracy constraint and the memory limit across all
three settings. These results motivate selecting compression policies
according to the model, workload, and deployment objective.
Appendix~\ref{sec:supp-universal} provides the detailed analysis.

\subsection{Search Under an Evaluation Budget}
Because every evaluation costs GPU time, the search must decide which
policies to measure. Early evaluations should cover different compression
choices; later ones should refine promising regions or back off after an
accuracy violation. The useful next step depends on what has been measured,
which is the decision \system delegates to the LLM planner.

\section{Problem Formulation}
For a given model, workload, and hardware platform, we seek compression
policies that reduce inference latency and memory use while keeping
accuracy loss within a specified limit. The deployment scenario $s$
specifies the model, workload, hardware, and deployment requirements.
Its supported compression policies form the search domain
$\mathcal{D}(s)$.

Let $A(x)$ denote the validation accuracy of policy $x$ and $A_0>0$
the accuracy of the dense reference. The relative accuracy loss is
\begin{equation}
\Delta_A(x)=\frac{A_0-A(x)}{A_0}.
\end{equation}
The feasible set $\mathcal{F}_s$ contains policies that satisfy
$\Delta_A(x)\leq\epsilon$ and the execution requirements of the
scenario, where $\epsilon$ is the maximum allowed relative accuracy
loss.

We minimize three performance objectives: time to first token (TTFT),
prefill latency, and peak device memory. We denote these objectives
by $\mathbf{f}(x)$. The search is hardware-aware because these objectives
are measured on the target accelerator; another accelerator changes the
measurements, not the method. Among the evaluated policies
$S\subseteq\mathcal{D}(s)$, the feasible Pareto set is
\begin{equation}
P(S)=
\left\{
x\in S\cap\mathcal{F}_s :
\nexists x'\in S\cap\mathcal{F}_s,\;
\mathbf{f}(x')\prec\mathbf{f}(x)
\right\}.
\end{equation}
Here, $\mathbf{f}(x')\prec\mathbf{f}(x)$ means that $x'$ is no worse
than $x$ on any objective and strictly better on at least one.

The controller uses feedback from previous evaluations to select
the next policies to evaluate. Given a budget $B$ of distinct evaluations, the
goal is to approximate the feasible Pareto set
$P^\star=P(\mathcal{D}(s))$, identifying policies with different
latency--memory trade-offs that satisfy the accuracy constraint.

\section{System Design}
\begin{figure*}[t]
\centering
\includegraphics[width=\textwidth]{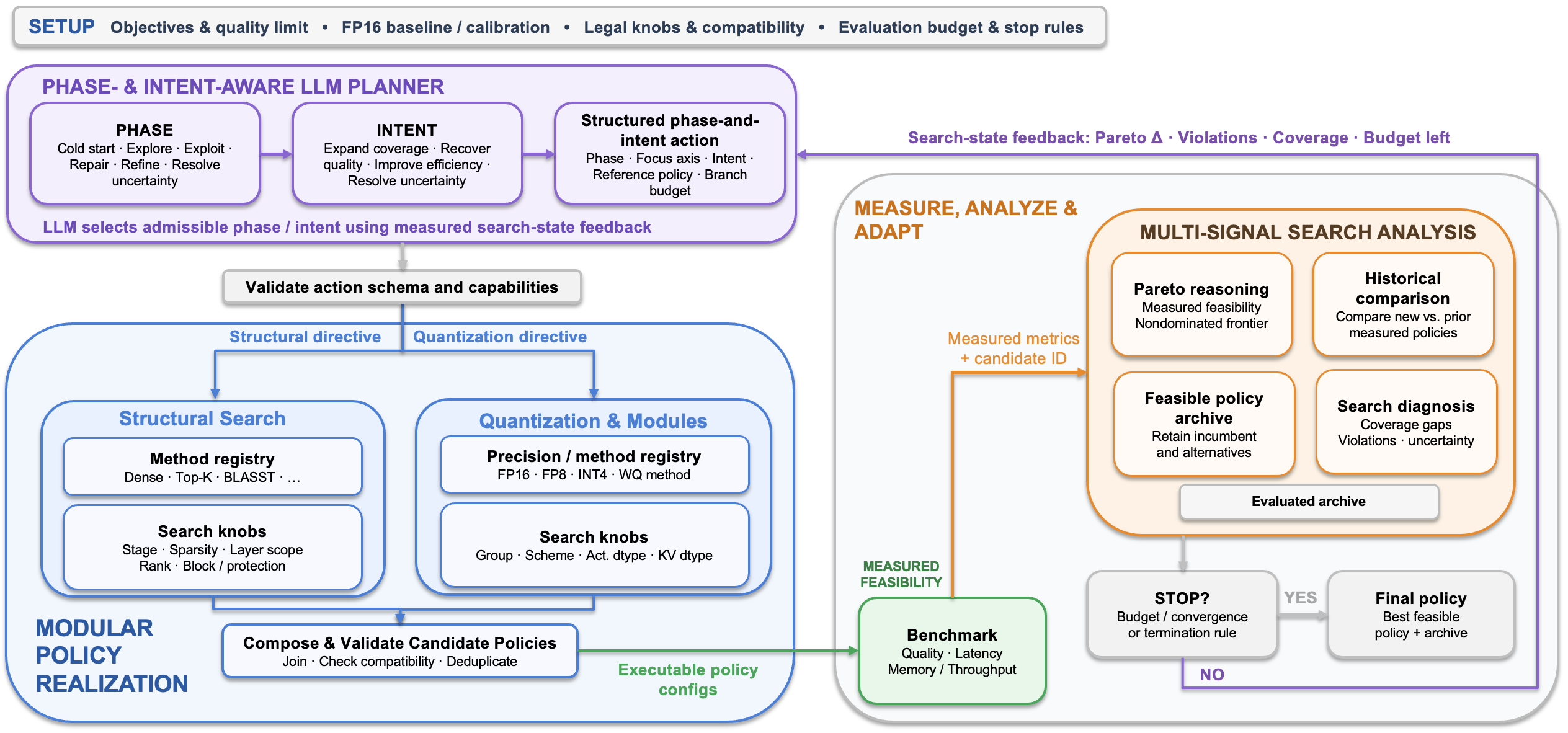}
\vspace{-10pt}
\caption{\system search workflow. Setup fixes the objectives, relative
accuracy-loss limit, supported policy domain, compatibility rules, and budgets. The LLM
chooses a phase-and-intent plan from measured search state. The deterministic
resolver selects compatible policies not previously selected in the run,
the execution layer measures them,
and the results update feasibility, the policy archive, and the Pareto frontier
before the next planner call.}
\label{fig:overview}
\end{figure*}

\system repeats three steps until the budget is spent (Figure~\ref{fig:overview}). The LLM planner reads a summary of the measurements so far and chooses what kind of step to take and in which direction. The resolver turns that direction into specific compatible, untested policies. Measuring those policies updates the search state for the next step. This section describes each step.

\subsection{Search Initialization}
Before search, \system fixes the scenario, supported policy domain,
accuracy constraint, and budgets. The registry supplies compatibility rules,
calibration requirements, and execution backends. Each run combines one
sparsity method with weight-precision and low-rank KV choices.

The model profile supplies the layer, attention, and context properties,
while dense-reference measurements provide baseline accuracy and
performance. Together, these inputs initialize the search state $H_0$.
During search, $H_t$ contains the deployment scenario, method registry,
and accumulated policy evaluations.

\subsection{Closed-Loop Search}
Algorithm~\ref{alg:loop} describes the search loop. At iteration $t$,
the planner receives a summary $o_t$ of the current state $H_t$ and
produces a phase-and-intent plan $a_t$. The resolver selects up to
$k_{\mathrm{fb}}$ candidate policies, whose evaluation results update
the search history and feasible Pareto set.

The planner receives new feedback after all $k_{\mathrm{fb}}$ policies
are evaluated. We compare $k_{\mathrm{fb}}\in\{1,4\}$. Search stops
when the planner-call or evaluation budget is exhausted. The final policy
is chosen using a selection rule fixed before search.

\begin{algorithm}[t]
\caption{LLM phase-and-intent planning with deterministic exact-policy selection.}
\label{alg:loop}
\begin{algorithmic}[1]
\REQUIRE Deployment scenario $s$, baseline $b$, supported domain $\mathcal{D}$, method
registry $M$, budgets $B_{\mathrm{plan}}$ and $B_{\mathrm{cand}}$, candidates per
planner call $k_{\mathrm{fb}}$
\STATE Initialize search state $H_0$ and set $t\leftarrow 0$
\WHILE{$H_t.\mathrm{planner\ calls}<B_{\mathrm{plan}}$ and
$H_t.\mathrm{evaluated}<B_{\mathrm{cand}}$}
  \STATE $o_t\leftarrow\mathrm{Summarize}(H_t)$
  \STATE Request typed phase-and-intent action $a_t$
  \IF{the client fails or $a_t$ is missing, malformed, or schema-invalid}
    \STATE $a_t\leftarrow\mathrm{StateAwareFallback}(o_t)$
  \ENDIF
  \STATE Validate $a_t$ against the action schema
  \STATE $k_t\leftarrow\min(k_{\mathrm{fb}},
  B_{\mathrm{cand}}-H_t.\mathrm{evaluated})$
  \STATE $X_t\leftarrow\mathrm{ResolveTopKPolicies}
  (a_t,\mathcal{D},M,H_t,k_t)$
  \FOR{$x\in X_t$ in resolver order}
    \STATE Validate and instantiate $x$; execute and measure it
    \STATE Save result, backend, fallback, achieved sparsity, and source
    \STATE Mark missing evidence infeasible; update the Pareto set and archive
  \ENDFOR
  \STATE Form and save $H_{t+1}$ from the updated search history
  \STATE $t\leftarrow t+1$
\ENDWHILE
\STATE \textbf{return} highest-scoring feasible archived policy under the fixed selection rule
\end{algorithmic}
\end{algorithm}

\subsection{LLM Search Planning}
The planner receives the deployment requirements, method capabilities,
current Pareto set, coverage gaps, accuracy violations, and remaining
budget. It produces a structured search plan:
\begin{equation}
a_t=(g_t,u_t,K_t,i_t,r_t),
\end{equation}
where $g_t$ is the phase, $u_t$ the search goal, $K_t$ the focus axes,
$i_t$ the selection intent, and $r_t$ an optional previously evaluated
reference policy.

The phase specifies the purpose of the search step, such as exploration,
exploitation, or repair. The intent guides candidate selection toward
untested settings, stronger or weaker compression, nearby policies,
or the observed accuracy boundary. The planner chooses this direction
without specifying exact compression values.
Appendix~\ref{sec:supp-planner} provides the complete schema.

\subsection{Deterministic Policy Selection}
The resolver validates the plan, excludes incompatible and previously
evaluated policies, and ranks the remaining candidates using the
selection intent and measured search state. It selects up to
$k_{\mathrm{fb}}$ policies with deterministic tie breaking.
Appendix~\ref{sec:supp-resolver} gives the ranking procedure.

For example, when an FP8 policy with requested prefill sparsity of 0.75
narrowly violates the accuracy constraint, a repair plan with a
less-aggressive intent prioritizes lower sparsity targets, such as 0.50.
The planner supplies the direction; the resolver selects the specific
policy.

\subsection{Policy Execution and Measurement}
\label{sec:evidence}
The registry defines each method's supported settings, interpretation of
sparsity, calibration requirements, and execution backend. A policy combines a registered model
checkpoint, optional low-rank KV projection, and one sparsity mechanism. For
BLASST, a calibration map converts each requested sparsity target to a threshold
for the selected model checkpoint, layer placement, inference stage, and
sequence length. On MI350X,
the prefill path uses TokenSpeed's causal multi-head attention (MHA) and
grouped-query attention (GQA)
kernels~\cite{tokenspeed2026}.
Appendices~\ref{sec:supp-domain}, \ref{sec:supp-calibration},
and~\ref{sec:supp-runtime} give the full protocol.

\subsection{Feedback and Final Selection}
A policy is feasible if it meets the accuracy constraint and execution
requirements. The archive keeps all measured policies, tracks its nondominated
feasible subset, and prevents repeated evaluation. The next observation
summarizes the frontier, coverage gaps, violations, recent focus, and
remaining budget.

A client or schema failure invokes a deterministic planner-action fallback
based on the same archive. At the end of a run, the fixed selection rule gives
equal weight to improvement over the dense reference in TTFT, prefill latency, and peak
memory. Only feasible policies evaluated in that run are eligible. Ties prefer
smaller relative accuracy loss and then the first candidate identifier (ID)
in lexicographic order. Because TTFT and prefill latency are nearly identical,
Appendix~\ref{sec:supp-objective-sensitivity} repeats the comparison without
TTFT; \system still reaches zero regret and selects the same policy.
The failure and resume rules are given in Appendix~\ref{sec:supp-failures};
complete audit records are described in Appendix~\ref{sec:supp-audit}.

\section{Implementation}
\system uses Python schemas to validate planner actions and registries
to connect compression methods to execution backends. The planner uses GPT-4.1-mini with schema-constrained
output. Hardware measurements use PyTorch with AMD ROCm\texttrademark{} 7.1 for Qwen/Llama and ROCm 7.2 for GPT-OSS. Exact software revisions and planner settings are recorded with each experiment.

Each run records its configuration, planner actions, selected policies,
and measurements. These records allow search trajectories to be
inspected and replayed. Appendix~\ref{sec:supp-audit} describes the
recording and consistency checks.

Low-rank bases and sparsity thresholds are calibrated once per model and
fixed before search. Each evaluation records the execution backend and, for
BLASST prefill, the achieved tile skipping alongside the requested sparsity.

\section{Evaluation Methodology}
To compare search methods exactly, we first measure every policy in each
domain. A search method sees a stored measurement only when it proposes that
policy, so it observes what it would have measured online, while the complete
table tells us which policies are optimal. Unselected measurements and the
oracle Pareto labels stay hidden from every method.

The evaluation addresses seven questions: what compression trade-offs are
available, how effectively \system recovers them, what LLM guidance
contributes, how much planning costs, how search performs across models
and context lengths, how stable the frontier is and what search costs in
GPU time, and whether selected policies deliver performance savings while
meeting the held-out accuracy constraint.
\subsection{Model, Data, and Workload}
The primary study uses Qwen3-8B~\cite{yang2025qwen3} at 32K, with five attempted
seeds per search method. We compare the dense FP16 base model with
FP8 and INT4-AWQ checkpoints~\cite{lin2024awq}.
The 8K comparisons evaluate Qwen3-8B and Meta-Llama-3-8B-Instruct
\mbox{\cite{dubey2024llama3}} using the same 333-policy domain, accuracy
constraint, objectives, and budget of 120 distinct evaluations as
the primary study, with ten attempted runs per method. All configurations
use fixed revisions of the base and quantized checkpoints without rotary
position embedding (RoPE) extension. Appendix~\ref{sec:supp-scope} lists these
revisions.

We extend the evaluation to GPT-OSS-20B~\cite{openai2025gptoss} at 8K
and 32K to assess \system on a different attention architecture. Unlike
Qwen3-8B's full attention, GPT-OSS-20B alternates full-attention and
sliding-window layers; BLASST is applied to its full-attention layers.
The released microscaling 4-bit floating-point (MXFP4) weights are
dequantized at load time for bfloat16 (BF16) execution. Each context has
a complete 111-policy domain, with precision fixed and the same low-rank
removal, stage, sparsity, and placement choices. Each method receives 64 distinct
evaluations over ten seeds. \system and Matched Rules refresh feedback every four
evaluations. Appendix~\ref{sec:supp-gptoss} provides details.

Calibration uses fixed RULER snapshots spanning 4K--32K
contexts~\cite{hsieh2024ruler} to fit sparsity thresholds and low-rank
bases. Quality evaluation uses LongBench v2~\cite{bai2025longbenchv2},
with its 503 examples stratified by domain, difficulty, and length
into 100 validation and 403 held-out examples. Search uses validation
results only. Final search policies and policies selected for deployment
objectives are fixed before held-out evaluation; each distinct selected
policy is evaluated once on the held-out split. We use the official
zero-shot prompt and first/last-half truncation.

\subsection{Measurement Pipeline}
\label{sec:pipeline}
Each policy is measured twice, once for quality and once for speed, because
the two need different tools.

\paragraph{Quality.}
Hugging Face Transformers loads the fixed tokenizer and checkpoint and builds
the official LongBench-v2 zero-shot prompt, truncated to the context budget
after reserving room for the answer: 128 new tokens for Qwen/Llama and 512
for GPT-OSS, at temperature 0.1. GPT-OSS uses its native chat template with
low reasoning effort. Our own generation loop, rather than the default
Transformers generation, installs the policy's quantized checkpoint, low-rank
KV projection, and sparse attention for prefill and decode, and logs the
backend and any fallback for every example.

\paragraph{Runtime.}
Latency is not measured through Transformers. Prefill runs on TokenSpeed's
causal attention kernels on MI350X at batch size one, with exactly 32,768
input tokens in the primary study, 8,192 in the 8K comparisons, and 8,192
or 32,768 for GPT-OSS. Each configuration runs three warmups and ten timed
repetitions measured with GPU device events; we report the median. TTFT
covers the prefill forward pass and selection of the first token on the
device, excluding host tokenization and serving overhead; compression setup
and calibration lookup happen before timing starts. Peak memory comes from
the PyTorch device allocator, and measurements that use a backend fallback
are rejected. In the primary study, policies that differ only in their decode
settings share a prefill configuration, leaving 135 distinct prefill
configurations. All completed without fallback, with a maximum coefficient
of variation of 0.302\%, below the predeclared 5\% gate.

Reported latency and memory are normalized to the dense reference for the
same model and workload: FP16 for Qwen/Llama and BF16 for GPT-OSS. Dense
equals one, and lower is better; the normalization does not change the
search objectives. Appendices~\ref{sec:supp-setup} and~\ref{sec:supp-runtime}
give software revisions and the full repeatability check.

\subsection{Fixed Search Domain}
The Qwen/Llama domain combines three weight precisions, three low-rank removal ratios,
and 37 structural policies. A structural policy is either dense or selects one
of three BLASST stages, three sparsity targets, and four layer placements:
\begin{equation}
\begin{aligned}
|\mathcal{D}|={}&3_{\mathrm{precision}}\times3_{\mathrm{rank}}\\
&\times\left(1_{\mathrm{dense}}+3_{\mathrm{stage}}\times
3_{\mathrm{target}}\times4_{\mathrm{placement}}\right)=333.
\end{aligned}
\end{equation}
Sequence length and the $128\times64$ tile geometry are deployment conditions,
not search settings. Appendix~\ref{sec:supp-domain} lists the exact values and
policy representation. Fixing precision to BF16 gives $3\times37=111$
GPT-OSS policies per context.

For Qwen/Llama, 120 distinct evaluations cover 36\% of the 333-policy domain. Most
policies remain unobserved, but the budget still allows several rounds of
feedback. GPT-OSS uses 64 evaluations of its 111-policy domain.
The 10\% accuracy-loss
limit is a service-quality constraint fixed before the comparison. It allows the
search to study compression trade-offs while rejecting large quality losses.

Decode and combined policies contribute correctness and quality observations
through the reference backend. Latency objectives use the kernel-measured
prefill latency (Section~\ref{sec:pipeline}).

\subsection{Baselines and Comparison Protocol}
We compare Random Search, the multi-objective tree-structured Parzen estimator
(MOTPE)~\cite{bergstra2011tpe,akiba2019optuna,ozaki2020motpe},
NSGA-II~\cite{deb2002nsga2} in the primary study, a deterministic
state-aware planner, a one-shot LLM, optimization by prompting
(OPRO)~\cite{yang2024opro}, and \system at the study-specific budgets.
Controlled comparisons include Matched Rules, which retains \system's
resolver and candidates per update but replaces LLM planning with fixed
rules; Randomized Planner, which samples valid planner actions using the
same resolver; Hash Selection, which selects unseen policies without measured
feedback; and Direct Policy, which asks the LLM to construct exact
configurations from the available compression settings and compatibility rules, with
feedback on rejected proposals. All reported \system runs use the same planner model,
phase-and-intent schema, and resolver, without fine-tuning the planner.

All methods share the policy domain, objectives, normalization, and budget.
The budget counts distinct policy evaluations; proposing an already measured
policy returns its stored measurements at no cost. MOTPE and NSGA-II
therefore receive the same budget as \system and can revisit policies
freely; both use their standard Optuna settings. A run that stops proposing new policies keeps
its archive for the rest of the budget. OPRO is scored over its 120 or 64
proposals, as in its original prompt loop. Results at smaller budgets use
prefixes of the same search trajectory. Differences between methods use
paired 95\% bootstrap intervals over seeds.

OPRO receives policy metadata and a scalar score for prior proposals,
whereas \system receives the structured search state and emits a
phase-and-intent action. The deterministic planner uses the same state representation,
validation, deduplication, and budget controls, but selects one policy
at a time with its own state-aware heuristic. Matched Rules instead
uses \system's resolver to isolate the contribution of LLM planning.
Averages use completed runs; Appendices~\ref{sec:supp-comparison}
and~\ref{sec:supp-audit} give completion counts, settings, and audit
records.

\subsection{Metrics and Statistics}
We evaluate search quality using frontier coverage and hypervolume regret.
Coverage measures how many oracle trade-offs search recovers, while
hypervolume regret measures the gap in objective-space volume between
the recovered frontier and the oracle. For evaluated policies $S$,
hypervolume regret is
\begin{equation}
R_{\mathrm{HV}}(S)
=
\mathrm{HV}(P^\star)-\mathrm{HV}(P(S)),
\end{equation}
using fixed normalization and a shared reference point within each
study. Lower regret indicates better coverage of the oracle's
performance trade-offs.

Exact-policy coverage measures the fraction of oracle Pareto policies
recovered. Objective-front coverage groups policies with identical
measured objective values and measures the fraction of distinct
oracle trade-offs recovered. Coverage area under the curve (AUC) averages
exact-policy coverage over the 120 evaluations.
A deployment rarely needs only the exact Pareto policies: when a memory
cap, latency target, or held-out check changes, it needs good
alternatives that are already measured. We therefore measure the breadth
of the returned archive. A policy is \emph{near-optimal} if it is
feasible and within 5\% of some oracle Pareto policy on every objective;
near-front coverage is the fraction of near-optimal policies a method
evaluates. We also count feasible policies found.

We use two-sided 95\% Wilson confidence intervals (CIs) for success
proportions and held-out accuracy, and report exact success counts.
Means use 2,000 bootstrap resamples with a fixed seed.
Held-out accuracy is reported for the final search policies, and hardware
results use median timing. Appendix~\ref{sec:supp-analysis} gives the full
statistical protocol.

\begin{figure*}[tp]
\centering
\includegraphics[width=0.95\textwidth]{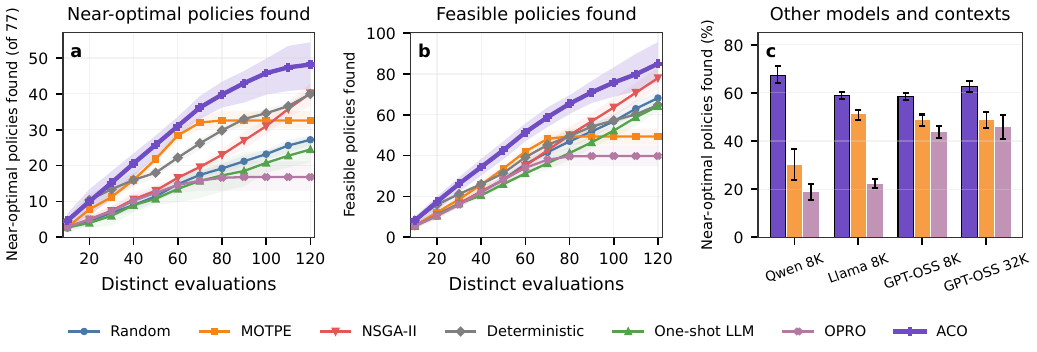}
\caption{Breadth of the measured archive. (a, b) Qwen3-8B at 32K from replay of the MI350X-measured oracle: near-optimal policies (feasible and within 5\% of an oracle Pareto policy on every objective; 77 of 333) and feasible policies found as distinct evaluations increase. Lines are means and bands are 95\% bootstrap intervals across completed runs; a run that stops proposing new policies keeps its archive. (c) Share of near-optimal policies found by \system, MOTPE, and OPRO in the other four settings; error bars are 95\% bootstrap intervals over ten seeds, and Appendix~\ref{sec:supp-cross-intervals} gives paired differences.}
\label{fig:breadth}
\end{figure*}

\section{Results}
\label{sec:results}
\subsection{Compression Trade-offs}
On Qwen3-8B at 32K, four policies form the feasible Pareto frontier,
offering different balances of latency and memory under the accuracy
constraint. We evaluate how well search recovers these trade-offs
within a limited evaluation budget.

\begin{table*}[tbp]\centering\footnotesize
\caption{Qwen3-8B 32K search results at 120 distinct evaluations over 333 policies.
\system evaluates one policy per planner call. Brackets are 95\% bootstrap
intervals across completed runs. Oracle recovery counts exact matches to the
four Pareto policies. MOTPE stops proposing new policies before the budget;
OPRO is shown at 120 proposals.}
\label{tab:search}
\begin{tabular}{lcccc}\toprule
Method & \shortstack{Hypervolume regret\\($10^{-4}$) $\downarrow$} & \shortstack{Distinct\\evaluated} & \shortstack{Feasible\\found $\uparrow$} & \shortstack{Oracle policies\\recovered (of 4) $\uparrow$} \\\midrule
\system & \textbf{0.00} [0.00,0.00] & 120 & \textbf{85.0} [76.2,95.6] & \textbf{4.0} [4.0,4.0] \\
Deterministic Planner & 94.77 [47.24,137.12] & 120 & 64.8 [64.4,65.0] & 1.2 [1.0,1.6] \\
MOTPE & \textbf{0.00} [0.00,0.00] & 70.4 [67.8,73.2] & 49.4 [45.4,53.2] & \textbf{4.0} [4.0,4.0] \\
NSGA-II & 0.01 [0.00,0.04] & 120 & 78.0 [72.8,83.2] & 3.4 [2.6,4.0] \\
Random Search & 2.62 [1.21,3.99] & 120 & 68.2 [65.8,71.0] & 1.4 [0.6,2.2] \\
One-shot LLM & 8.97 [2.57,16.26] & 120 & 64.3 [61.5,66.5] & 0.8 [0.0,1.5] \\
OPRO & 4.54 [1.66,7.97] & 72.6 [67.2,79.6] & 39.8 [35.0,45.0] & 1.0 [0.2,1.8] \\
Hash Selection & 0.54 [0.04,1.46] & 120 & 68.6 [65.2,72.2] & 2.4 [2.0,2.8] \\
\bottomrule
\end{tabular}
\end{table*}

\subsection{Search Effectiveness}
With one policy evaluation between planner calls, \system recovers all four oracle
Pareto policies with zero hypervolume regret in all five primary-study runs
(Table~\ref{tab:search}). It also finds the most feasible policies, 85.0 on
average, compared with 78.0 for NSGA-II, 68.2 for Random Search, and 49.4
for MOTPE.

\system returns the broadest set of near-optimal policies at every budget
(Figure~\ref{fig:breadth}a and Table~\ref{tab:frontier-efficiency}). At
120 evaluations it has measured 48.2 of the 77 near-optimal policies,
compared with 40.2 for NSGA-II, 32.6 for MOTPE, and 16.8 for OPRO, and its
paired advantage excludes zero against every baseline except Matched
Rules. The gap widens with the budget because \system keeps proposing
compatible, untested policies near the frontier, whereas MOTPE stops
proposing new policies after 66--75 distinct evaluations, and OPRO
evaluates about 73 distinct policies in 120 proposals. MOTPE completes this four-policy frontier in fewer evaluations
(Appendix~\ref{sec:supp-complete-front}), but its archive then stops
growing. The advantage holds across models and contexts
(Figure~\ref{fig:breadth}c and Section~\ref{sec:transfer}).

\begin{table*}[tbp]
\centering
\caption{Near-optimal policies found for Qwen3-8B at 32K using the MI350X-measured oracle. A policy is near-optimal if it is feasible and within 5\% of some oracle Pareto policy on every objective; 77 of the 333 policies qualify. Entries are means with 95\% bootstrap intervals across completed runs. The last column is the paired difference from ACO at 120 distinct evaluations; One-shot LLM completed four of five runs and has no paired entry. ACO uses one candidate per update and Matched Rules uses four; Appendix~\ref{sec:supp-planner-efficiency} compares both at four. A run that stops proposing new policies keeps its archive.}
\label{tab:frontier-efficiency}
\footnotesize
\setlength{\tabcolsep}{5pt}
\begin{tabular}{lcccc}
\toprule
& \multicolumn{3}{c}{Near-optimal policies found $\uparrow$} & ACO $-$ method \\
\cmidrule(lr){2-4}
Method & @40 & @80 & @120 & at 120 \\
\midrule
ACO & \textbf{20.6} [17.0, 23.4] & \textbf{39.8} [36.2, 43.4] & \textbf{48.2} [41.4, 54.4] & -- \\
Matched Rules & 19.8 [15.6, 24.0] & 31.0 [26.0, 36.0] & 42.2 [35.8, 47.4] & +6.0 [$-$2.2, +13.8] \\
Deterministic Planner & 16.0 [14.0, 18.0] & 29.8 [28.8, 30.6] & 40.0 [39.0, 41.2] & +8.2 [+0.8, +14.6] \\
MOTPE & 16.0 [14.2, 17.8] & 32.6 [30.4, 35.2] & 32.6 [30.4, 35.2] & +15.6 [+9.8, +20.2] \\
NSGA-II & 10.6 [9.6, 11.8] & 23.0 [21.6, 24.4] & 40.2 [36.6, 43.0] & +8.0 [+4.2, +11.8] \\
Random Search & 9.0 [7.4, 10.4] & 19.2 [17.8, 20.6] & 27.2 [25.6, 28.4] & +21.0 [+14.0, +28.4] \\
One-shot LLM & 9.0 [7.0, 10.0] & 17.2 [12.8, 21.5] & 24.5 [21.0, 28.0] & -- \\
OPRO & 10.2 [8.2, 12.6] & 16.6 [13.0, 20.6] & 16.8 [13.0, 21.2] & +31.4 [+24.2, +35.8] \\
Hash Selection & 10.4 [9.4, 11.8] & 21.4 [17.8, 25.0] & 29.0 [26.0, 32.2] & +19.2 [+11.8, +27.0] \\
\bottomrule
\end{tabular}
\end{table*}

Hypervolume saturates early on this domain: every completed run of every
method reaches 95\% of oracle hypervolume within a median of two to five
evaluations. We therefore compare methods by which policies they recover
and report selected-policy latency and memory alongside search metrics.
\system recovers both the latency-first and memory-first oracle policies
in every primary run, so both deployment objectives are served without
additional policy evaluations. Appendix~\ref{sec:supp-profile-recovery}
reports deployment-objective recovery across budgets, and
Appendix~\ref{sec:supp-diagnostics} provides additional search diagnostics.

\begin{table*}[!t]
\centering\footnotesize
\caption{Planning overhead and search outcomes on Qwen3-8B at 32K using
the MI350X-measured oracle. Candidates per update specifies how many policies
are evaluated before incorporating new feedback. Each run uses a budget of
120 distinct evaluations. LLM calls and logged tokens are totals across five runs;
search outcomes are means with 95\% bootstrap confidence intervals in brackets.
Matched Rules uses no LLM calls; Direct Policy permits up to three LLM
attempts per proposal.}
\label{tab:planner-efficiency-main}

\setlength{\tabcolsep}{5pt}
\begin{tabular}{@{}lrrrrrr@{}}
\toprule
Controller & \shortstack{Candidates\\per update} & \shortstack{LLM\\calls $\downarrow$} & \shortstack{Logged\\tokens (M) $\downarrow$} &
\shortstack{Hypervolume regret\\($10^{-4}$) $\downarrow$} & \shortstack{Oracle policies\\recovered (of 4) $\uparrow$} &
\shortstack{Feasible\\policies $\uparrow$} \\
\midrule
\system & 1 & 600 & 11.31 & \textbf{0.00} [0.00,0.00] & \textbf{4.0} [4.0,4.0] & \textbf{85.0} [76.2,95.6] \\
\system & 4 & 150 & 2.80 & \textbf{0.00} [0.00,0.00] & \textbf{4.0} [4.0,4.0] & 81.2 [74.8,85.2] \\
Matched Rules & 4 & \textbf{0} & \textbf{0.00} & 2.49 [0.97,4.08] & 2.4 [1.2,3.4] & 78.8 [72.6,83.6] \\
Direct Policy & 1 & 1,027 & 28.07 & 1.59 [0.07,3.32] & 1.6 [1.2,2.0] & 60.0 [58.0,61.6] \\
\bottomrule
\end{tabular}
\end{table*}

\subsection{Effect of LLM Guidance}
We compare LLM planning with fixed rules and randomized planner actions,
and compare phase-and-intent planning with direct policy generation.
The planner controls share the resolver, four-policy feedback interval,
and budget of 120 distinct evaluations. Increasing the batch from one
to four evaluations per LLM call preserves complete frontier recovery
in all five runs while reducing calls and logged tokens by approximately
75\% (Table~\ref{tab:planner-efficiency-main}).

\paragraph{LLM planning versus fixed rules.}
With four candidates per update, \system recovers all four oracle
Pareto policies in every run, compared with 2.4 on average for
Matched Rules. Both controllers use the same state representation,
resolver, feedback interval, and evaluation budget; the search plan
comes from either the LLM or fixed rules. Across five paired runs,
\system improves coverage AUC over Matched Rules by 0.217
(95\% bootstrap interval: 0.071--0.425).

\paragraph{LLM planning versus randomized actions.}
With randomized planner actions and the same resolver, both controllers
reach nearly the full frontier (95\% and 100\% final coverage), but LLM
planning directs the budget toward better policies: across five paired
runs, \system measures 9.2 more near-optimal policies (95\% paired
bootstrap interval: 1.8--14.0) and 9.4 more feasible policies
(3.6--14.6). Appendix~\ref{sec:supp-planner-efficiency}
reports both controls.

\paragraph{Planning versus direct policy generation.}
With one policy evaluation between planner calls, \system recovers all four oracle
Pareto policies, compared with 1.6 on average for Direct Policy,
while using fewer LLM calls and logged tokens. Direct Policy uses
accepted LLM outputs for 515 of 600 evaluations; the remaining 85
use its deterministic fallback. All 600 \system responses pass
validation, and its resolver selects compatible, previously untested
policies. These results support phase-and-intent planning with
deterministic policy selection for this search task.
Appendix~\ref{sec:supp-audit} gives the interface accounting.

Appendix~\ref{sec:supp-trace} shows a representative search trajectory.
Section~\ref{sec:discussion} and Appendix~\ref{sec:supp-offgrid} show the
resolver generating a setting between grid points.

\subsection{Search Across Models and Context Lengths}
\label{sec:transfer}
We repeat the comparison for Qwen3-8B and Llama-3-8B at 8K with 120
distinct evaluations and for GPT-OSS-20B at 8K and 32K with 64.
\system and Matched Rules use four candidates per update.
Table~\ref{tab:cross-setting} reports two measures for every method: the
share of near-optimal policies found and the share of the Pareto front
recovered. Averaged over the four settings, \system is highest on both.

\begin{table*}[!tb]
\centering\footnotesize
\caption{Search in four further settings using MI350X-measured oracles: Qwen3-8B and Llama-3-8B at 8K (333 policies, 120 distinct evaluations) and GPT-OSS-20B at 8K and 32K (111 policies, 64 distinct evaluations), ten seeds per method. Near-optimal: share of the feasible policies within 5\% of an oracle Pareto policy on every objective that the method measured. Pareto-front coverage: share of the oracle's distinct Pareto trade-offs recovered. Bold marks the highest value in each column. \system and Matched Rules use four candidates per update. Appendix~\ref{sec:supp-cross-intervals} gives paired 95\% intervals.}
\label{tab:cross-setting}
\setlength{\tabcolsep}{4pt}
\begin{tabular}{@{}lrrrrrrrrrr@{}}
\toprule
& \multicolumn{5}{c}{Near-optimal policies found (\%) $\uparrow$} & \multicolumn{5}{c}{Pareto-front coverage (\%) $\uparrow$} \\
\cmidrule(lr){2-6}\cmidrule(lr){7-11}
Method & \shortstack{Qwen\\8K} & \shortstack{Llama\\8K} & \shortstack{GPT-OSS\\8K} & \shortstack{GPT-OSS\\32K} & \textit{Mean} & \shortstack{Qwen\\8K} & \shortstack{Llama\\8K} & \shortstack{GPT-OSS\\8K} & \shortstack{GPT-OSS\\32K} & \textit{Mean} \\
\midrule
\system & 67.4 & \textbf{59.0} & 58.6 & 62.6 & \textbf{61.9} & \textbf{80.0} & \textbf{97.0} & \textbf{76.7} & 70.0 & \textbf{80.9} \\
Matched Rules & 63.4 & 56.1 & 57.8 & \textbf{65.2} & 60.7 & 76.7 & \textbf{97.0} & 63.3 & 80.0 & 79.2 \\
Deterministic Planner & \textbf{86.8} & 29.2 & 56.4 & 63.6 & 59.0 & 66.7 & 60.0 & 66.7 & 70.0 & 65.8 \\
MOTPE & 30.0 & 51.1 & 48.7 & 48.8 & 44.6 & 53.3 & 92.0 & 73.3 & \textbf{100.0} & 79.7 \\
Random Search & 33.4 & 35.7 & \textbf{60.7} & 60.7 & 47.6 & 16.7 & 61.0 & 56.7 & 40.0 & 43.6 \\
One-shot LLM & 30.4 & 35.8 & 57.5 & 56.2 & 45.0 & 55.6 & 57.5 & 40.0 & 55.0 & 52.0 \\
OPRO & 18.7 & 22.3 & 43.8 & 45.7 & 32.6 & 13.3 & 39.0 & 36.7 & 40.0 & 32.2 \\
Hash Selection & 39.7 & 38.1 & 56.7 & 57.4 & 48.0 & 36.7 & 54.0 & 36.7 & 70.0 & 49.3 \\
\bottomrule
\end{tabular}
\end{table*}

Across the five settings, \system finds 6--32 more feasible policies per
run than MOTPE and 7--51 more than OPRO, and covers 8--37 percentage points
more of the near-optimal set than MOTPE and 15--49 points more than OPRO;
all paired 95\% intervals exclude zero (Table~\ref{tab:cross-intervals}).
Every \system run recovers at least half of the Pareto front, whereas
MOTPE and Matched Rules each have runs that recover none of it. On
Llama-3-8B, \system recovers the complete exact-policy Pareto set, including
alternatives with identical objective values, in six of ten runs, compared
with one for Matched Rules and none for MOTPE.

\begin{table}[!tb]
\centering\footnotesize
\caption{The policy \system returns, compared with the dense model. All runs return the same
policy. \system weighs TTFT, prefill latency, and peak memory equally (lower is better).
Accuracy uses 403 held-out examples not seen during search and may drop at most 10\%;
Appendix~\ref{sec:supp-heldout} gives confidence intervals.}
\label{tab:heldout-selected}
\setlength{\tabcolsep}{5pt}
\begin{tabular}{@{}lcc@{}}
\toprule
& Qwen3-8B, 32K & GPT-OSS-20B, 32K \\
\midrule
Policy & INT4 weights & 75\% sparse attention \\
Applied to & all layers & prefill, late layers \\
\midrule
TTFT & $+3.9$\% & $\mathbf{-29.9}$\% \\
Prefill latency & $+3.9$\% & $\mathbf{-29.9}$\% \\
Peak memory & $\mathbf{-32.7}$\% & $0.0$\% \\
\midrule
Held-out accuracy & $+0.9$\% & $-3.4$\% \\
\bottomrule
\end{tabular}
\end{table}

\subsection{Frontier Stability and Evaluation Cost}
\label{sec:stability-cost}
Feasibility is measured on 100 validation examples. Resampling them 2,000
times and recomputing the frontier gives a mean Jaccard similarity of 0.80
to the original frontier, and \system recovers 99\% of the resampled
frontiers on average. When feasibility requires the 95\% lower confidence
bound to satisfy the accuracy constraint, \system recovers 93\% of the
resulting frontier.

Measuring the 333-policy domain took 768 GPU-hours on MI350X, 2.3
GPU-hours per policy on average. \system recovers the complete primary frontier after
148 GPU-hours on average, 19\% of exhaustive measurement.

\subsection{Held-Out Accuracy of Selected Policies}
Search selects policies from validation and hardware measurements. Each
selected policy is then evaluated once on the 403 held-out examples and
passes if its held-out accuracy is within 10\% (relative) of the dense
model's. Table~\ref{tab:heldout-selected} shows what the search delivers.

On Qwen3-8B at 32K, every \system run selects INT4 weights with dense
attention. This policy cuts peak memory by 32.7\% and is slightly more
accurate than dense on the held-out set.
On GPT-OSS-20B at 32K, every run selects 75\% BLASST prefill sparsity on the
late layers, which cuts prefill latency by 29.9\% with a 3.4\% accuracy loss.
At 8K, the most frequently selected policy passes validation but not the
held-out check; Appendix~\ref{sec:supp-gptoss} reports both 8K selections.
Appendix~\ref{sec:supp-heldout} also reports two further Qwen policies
selected from the full measured domain for the latency-first and
accuracy-first objectives; both pass.

\section{Discussion and Limitations}
\label{sec:discussion}
\paragraph{When ACO helps.}
\system's advantage is the breadth of what it measures. It keeps proposing
compatible, untested policies near the frontier through the full budget,
and in all five settings it measures more feasible and near-optimal
policies than MOTPE and OPRO. MOTPE locates small frontiers quickly, but in
four of the five settings it stops proposing new policies after 41--78
distinct evaluations, and its archive stops growing. A broader measured archive serves deployments whose
priorities change: a new memory cap, latency target, or failed held-out
check can be met from policies already measured, without another search.

\paragraph{Extending ACO.}
Three properties carry \system beyond the evaluated domains. First, the
planner never emits configuration values, so its action space does not grow
with the domain; a larger domain changes only how many untested policies the
resolver scores. The planner's input grows with the measured history, not
with the domain: the first prompt is about 900 tokens for both the 111- and
333-policy domains, and each action is about 140 tokens. Layer-level choices
grow the domain combinatorially: fifteen prefill sparsity targets for each of
three layer groups, with the same precision and low-rank choices, give
30,375 policies, 91 times the 333-policy domain, so exhaustive measurement
is impractical. Second, the resolver can generate settings between
grid points: when measurements bracket the accuracy boundary, it proposes
the midpoint. In a one-step demonstration on Qwen3-8B at 32K
(Appendix~\ref{sec:supp-offgrid}), the midpoint target 0.625 remains
feasible, raises achieved tile skipping from 42.4\% to 52.8\%, and lowers
prefill latency by 9\% relative to the feasible grid anchor. Third, a new
compression method enters through the registry with its settings,
compatibility rules, and execution backend. The implementation already
registers score-based top-$k$ attention and position-based token dropping;
token eviction and KV-cache quantization would be added the same way.

\paragraph{Limitations.}
The oracles enable exact comparison but limit the domain to sizes that can
be measured exhaustively; layer-level domains are the next step. Replay
uses fixed measurements and does not capture measurement drift during
online search. Decode-side
sparsity is evaluated for accuracy; performance objectives use measured
prefill. All experiments use one planner model, one accelerator, and BLASST
as the sparsity mechanism. Appendix~\ref{sec:supp-scope} summarizes the
tested scope.

\section{Related Work}
\paragraph{Compression mechanisms.}
KIVI quantizes the KV cache to two bits~\cite{liu2024kivi},
KVTuner searches layer-wise mixed-precision KV policies~\cite{li2025kvtuner},
and SparseGPT and Wanda construct one-shot weight-pruning
masks~\cite{frantar2023sparsegpt,sun2024wanda}. Our focus is the controller that
combines compression choices with inference stage and layer placement, checks
their compatibility, and evaluates the resulting compression policy as a whole.

\paragraph{Hardware-aware compression search.}
HAQ uses reinforcement learning with hardware feedback to assign per-layer
bit widths~\cite{wang2019haq}, and AMC learns per-layer pruning
ratios~\cite{he2018amc}. APQ jointly searches architecture, pruning, and
quantization~\cite{wang2020apq}, and Once-for-All trains one network from
which hardware-specific subnetworks are selected~\cite{cai2020once}. These
methods search the parameters of one compression family or train a
specialized network. \system searches over existing compression methods
registered with their constraints; it does not introduce a new compression
method.

\paragraph{Conditional and multi-objective search.}
The tree-structured Parzen estimator (TPE) models conditional search
spaces~\cite{bergstra2011tpe}; MOTPE extends this approach to Pareto
optimization~\cite{ozaki2020motpe}, and Optuna provides an implementation
framework~\cite{akiba2019optuna}. NSGA-II is a standard evolutionary
multi-objective optimizer~\cite{deb2002nsga2}. We use both as conventional
baselines because the policy domain mixes categorical, ordered, and
conditional choices. In addition to measured outcomes, \system exposes
the meaning of each compression choice, coverage gaps, and quality violations to the planner. The
measured oracle enables equal-budget comparison.

\paragraph{LLM-guided optimization.}
OPRO proposes complete solutions from textual
optimization history~\cite{yang2024opro}; our implementation receives previously
evaluated policies and their scores from the same finite domain. LLAMBO uses LLMs to
warm-start Bayesian optimization and propose candidates from prior
evaluations~\cite{liu2024llambo}.
AFlow searches code-represented agent workflows~\cite{zhang2025aflow}, while
agent-system interfaces use LLM guidance within tool-validated performance
loops~\cite{wei2025agentsystem}. Our framework uses measured feedback to guide
LLM search decisions, while a deterministic resolver selects compatible,
untested compression policies. This separation combines adaptive search
with reliable policy construction and allows one LLM decision to guide
multiple evaluations.

\section{Conclusion}
\system combines LLM search planning with deterministic compression
policy selection. In the primary Qwen3-8B 32K study, it recovers all
four oracle Pareto policies within 120 distinct evaluations in every run,
using 19\% of the GPU time of exhaustive measurement. Matched comparisons
show better frontier recovery than fixed-rule planning and direct
policy generation, and more near-optimal policies than randomized planning. Evaluating four candidates per update preserves
complete recovery while reducing planner calls and logged tokens by
approximately 75\%.

Across five model and context settings, \system finds more feasible and
near-optimal policies than MOTPE and OPRO, and every run recovers at least
half of the Pareto front. Because the planner chooses search directions
rather than configuration values, the same loop extends to larger
layer-level domains, settings between grid points, and newly registered
compression methods. The selected policies reduce peak memory by 32.7\%
for Qwen3-8B at 32K and measured prefill latency by 29.9\% for GPT-OSS-20B
at 32K while meeting the held-out accuracy constraint. These results
support measured search for deployment-specific
compression policies, with held-out evaluation of the final selections.

\FloatBarrier
\section*{Acknowledgments}
This work was supported in part by Advanced Micro Devices, Inc. through the
AMD University Program's \mbox{AI \& HPC Cluster}. We are grateful to Ian
Colbert, Janarbek Matai, and Ralph Wittig for helpful discussions and valuable
feedback. We thank Hiroaki Yoshida for implementing the BLASST sparse prefill
kernel in TokenSpeed. We also thank Tom Papatheodore and Paul Hartke for their
support throughout the project.

\section*{AI Usage Disclosure}
AI assistants helped the authors write and debug experiment, analysis, and
plotting code, prepare figures and tables, and draft and revise the text.
The authors verified all results and are responsible for the content of the paper.

\newpage
\begingroup
\setlength{\bibsep}{2pt}
\urlstyle{same}
\bibliography{references}
\bibliographystyle{mlsys2025}
\endgroup

\clearpage
\appendix
\section*{Supplementary Material}

\section{Fixed Experimental Setup}
\label{sec:supp-setup}
Before comparison, we fix the model and dataset revisions, seeds, search domain,
runtime conditions, and measurement sources. Table~\ref{tab:frozen} summarizes
the primary Qwen3-8B 32K setup; the machine-readable run manifest records the full
configuration. Appendix~\ref{sec:supp-scope} records the aligned 8K setup and
the GPT-OSS extension.
We evaluate bfloat16 (BF16), 16-bit floating-point (FP16), 8-bit floating-point
(FP8), and 4-bit integer (INT4) weight artifacts. INT4 artifacts use
activation-aware weight quantization (AWQ), denoted INT4-AWQ.
Key-value (KV) compression and blocked attention sparsity via softmax
thresholding (BLASST) provide the structural compression choices.
Runtime measurements use AMD Instinct\texttrademark{} MI350X graphics processing
units (GPUs).

\begin{table*}[!t]\centering\footnotesize
\caption{Fixed experimental conditions for Qwen3-8B at 32K on MI350X. The run manifest records paths and revisions.}
\label{tab:frozen}
\begin{tabular}{>{\raggedright\arraybackslash}p{.18\textwidth}
                >{\raggedright\arraybackslash}p{.75\textwidth}}\toprule
Item & Fixed setting \\\midrule
Model & Qwen/Qwen3-8B, 36 layers; checkpoint revision \texttt{b968826d...}; BF16 checkpoint loaded and executed in FP16 as specified in the manifest; no rotary position embedding (RoPE) extension; maximum input 32,768. \\
Evaluated quantization artifacts & FP16/base, FP8 revision \texttt{220b46e3...}, and INT4-AWQ revision \texttt{4da05a8e...}. \\
Calibration & 1,000 examples from fixed RULER 4K, 8K, 16K, and 32K snapshots; query/key tiles $128\times64$; length-normalized monotone inverse fit for each quantization artifact, stage, and layer placement. \\
Task evaluation & THUDM/LongBench-v2 revision \texttt{2b48e494...}; 100 validation and 403 test examples; stratified by domain, difficulty, and length with seed 20261014. \\
Prompt/decoding & Official zero-shot multiple-choice prompt; official first/last-half truncation; temperature 0.1; at most 128 new tokens. \\
Runtime & MI350X; TokenSpeed prefill; reference decode; fallback forbidden; 3 warmups and 10 device-event repetitions; 32,768-token prefill followed by one output selection. \\
Software & TokenSpeed revision \texttt{0f8ed626...} plus checked-in skip-statistics patch; Triton \texttt{3.9.10.post20261008}. \\
Saved results & Candidate-level resume; duplicate candidates forbidden in the optimizer; append-only results. \\
\bottomrule\end{tabular}\end{table*}

\section{Compression Policy Domain}
\label{sec:supp-domain}
Each policy is a tuple
\begin{equation}
x=(q,r,m,\rho,\ell),
\end{equation}
where $q$ is a validated quantization-artifact identifier, $r$ is the low-rank
removal ratio, $m$ is the BLASST stage, $\rho$ is the requested sparsity
target, and $\ell$ is the layer placement. The Qwen/Llama quantization domain is
$q\in\{\mathrm{FP16},\mathrm{FP8},\mathrm{INT4\text{-}AWQ}\}$ and
$r\in\{0,0.25,0.50\}$.
Alongside one dense structural policy, the domain includes
\begin{equation}
\begin{aligned}
m&\in\{\mathrm{prefill},\mathrm{decode},\mathrm{combined}\},\\
\rho&\in\{0.25,0.50,0.75\},
\end{aligned}
\end{equation}
and four placements: all layers or the early, middle, or late third. For
the 36-layer Qwen3-8B model, these ranges are
\begin{equation}
\ell\in\{0{:}35,0{:}11,12{:}23,24{:}35\}.
\end{equation}
Combined mode ties prefill and decode targets.
Thus the structural count is $1+3\cdot3\cdot4=37$ and the complete domain has $3\cdot3\cdot37=333$ unique policies.

Sequence length and $128\times64$ tile geometry are deployment conditions
rather than search knobs.
Requested sparsity denotes the BLASST tile-sparsity target. We report the
achieved tile-skip rate separately, only from kernel counters. Neither
quantity denotes weight sparsity or KV-cache compaction.

\section{Calibration and Data Separation}
\label{sec:supp-calibration}
Calibration, search validation, and held-out evaluation serve different
purposes and are never pooled.

\paragraph{BLASST calibration.}
For each quantization artifact, placement, stage, and RULER length, the
calibration runner sweeps threshold scales with the execution geometry and
records achieved tile skipping.
There are $3\times4\times2\times4=96$ required calibration cells.
The calibration step produces no final output unless all required cells are complete and compatible.
The length-normalized mapping follows
\begin{equation}
\tau(L,\rho)=\frac{\alpha\exp(\beta\rho)}{L}.
\end{equation}
Prefill and cached $q_{\mathrm{len}}=1$ decode are fit separately.

\paragraph{Low-rank basis.}
The low-rank calibration subset contains 32 fixed examples, eight per RULER
length. FP16 obtains its calibrated basis directly. FP8 may reuse a
logical-weight basis only after checksum validation, while INT4 uses its own
basis. The production path uses a fixed whitened basis. Per-input singular
value decomposition (SVD), when enabled for diagnosis, is labeled
nondeployable and excluded from official comparisons.

\paragraph{LongBench v2.}
The benchmark contains 503 multiple-choice instances spanning realistic
long-context tasks. We use its source split only to construct a fixed, seeded
100/403 validation/test partition stratified by domain, difficulty, and length.
Search methods can observe validation outcomes for proposed policies. The
held-out split remains inaccessible during search and deployment-objective
selection. We evaluate the final policy and the deployment-objective policies
only after fixing their identities.

\section{Planner Interface}
\label{sec:supp-planner}
The large language model (LLM) planner uses a versioned system prompt whose key
restriction is: ``You do not enumerate raw knob values.'' The model instead
returns a JavaScript object notation (JSON) action with the fields in
Table~\ref{tab:planner-schema}.

\begin{table*}[!t]
\centering\footnotesize

\caption{Planner action schema.}
\label{tab:planner-schema}
\setlength{\tabcolsep}{3pt}
\renewcommand{\arraystretch}{1.04}
\begin{tabular}{@{}>{\raggedright\arraybackslash}p{.27\textwidth}
                    >{\raggedright\arraybackslash}p{.65\textwidth}@{}}\toprule
Field & Meaning \\\midrule
\texttt{phase} & cold start, exploration, exploitation, repair, or uncertainty resolution \\
\texttt{goal} & Pareto expansion, near-feasible repair, or coverage exploration \\
\texttt{focus\_axes} & one to three axes from quantization, low rank, BLASST mode, sparsity target, and layer placement \\
\texttt{selection\_intent} & coverage, more/less aggressive, near reference, or boundary \\
\texttt{reference\_candidate} & one previously measured policy identifier (ID) or null \\
\bottomrule
\end{tabular}
\end{table*}

The observation contains only the state needed for a decision: the
requirement, architecture, supported capabilities, prior observations,
coverage, tried axes, recent focus choices, feasible frontier, near-boundary
failures, refinement brackets, and remaining budgets. The evaluator supplies
all measurements and feasibility labels.

\subsection{Deterministic Exact-Policy Selection}
\label{sec:supp-resolver}
Given a valid action, the resolver performs the following fixed procedure:
\begin{enumerate}
  \item Validate the phase, goal, focus axes, selection intent, and optional measured reference policy.
  \item Remove policies outside the fixed domain or already evaluated in the run.
  \item Score every remaining policy using the additive rules below.
  \item Sort by descending score; break ties by descending seeded policy alias.
  \item Form a pool of at most 64 policies using the precision allocation
  below, then restore score order. The single-precision GPT-OSS domain
  does not use the 70\% precision cap.
  \item Select the first $k_{\mathrm{fb}}$ exact policies in resolver order,
  truncated by the remaining candidate budget, and save the plan and resolution
  trace. The experiments use $k_{\mathrm{fb}}\in\{1,4\}$.
\end{enumerate}

\paragraph{Candidate scores.}
Neighbor relationships connect an untested policy to an observed Pareto
policy, an objective incumbent, or one of the eight infeasible policies
with the smallest nonnegative excess accuracy loss. A neighbor differs
in exactly one of four groups: precision, low-rank removal, sparsity
configuration (stage and target together), or layer placement. A source
appearing in multiple roles contributes a relationship for each role.
Scores sum the following terms:
\begin{itemize}
  \item 4 if the candidate has any neighbor relationship.
  \item 1.5 per relationship whose changed group matches a planner focus axis.
  \item 1.5 per Pareto or objective-incumbent relationship when the phase is
  exploitation or the goal is Pareto expansion.
  \item 2 per near-feasible relationship when the phase is repair or the
  goal is near-feasible repair.
  \item $2/(1+n_a)$ for each focus axis $a$ when the phase is cold start,
  exploration, or uncertainty resolution, or the intent is coverage.
  Here $n_a$ counts evaluations with the candidate's value on that axis.
  Coverage counts track precision, low-rank removal, stage, and placement;
  the untracked sparsity-target count defaults to zero.
\end{itemize}
The grouped sparsity-configuration label does not match the separate
stage and target focus labels, so it receives no focus-match bonus.
When a reference policy is supplied, more- or less-aggressive intent
adds 3 if the compression level changes in the requested direction.
The level is $\rho+0.5r+q$, where $\rho$ is the maximum requested
sparsity across stages, $r$ is low-rank removal, and $q$ is 0 for
FP16/BF16, 0.25 for FP8, and 0.5 for INT4. Near-reference and boundary
intents instead add $\max(0,3-d)$, where $d$ counts differences across
the five policy axes. These terms use only policy settings and observed results.

\paragraph{Precision allocation.}
For $N$ untested policies, the target pool size is $T=\min(64,N)$.
The resolver reserves up to $\min(8,\max(1,\lfloor T/8\rfloor))$
highest-ranked policies per available precision, then fills the pool in
score order. With multiple precisions, each is capped at
$\max(1,\lfloor0.7T\rfloor)$ policies during filling; with one precision,
the cap is $T$. The selected pool is sorted back into score order before
returning the first $k_{\mathrm{fb}}$ policies. The comparison uses
policy aliases assigned by a seeded random permutation for tie breaking.

Each feedback step uses one LLM call for phase-and-intent planning. The resolver
maps the ranked policy IDs to registered policies, validates
them, and runs them in resolver order before refreshing planner feedback. A
state-aware fallback handles a failed LLM call; the reported \system runs never
invoke it.

The finite-domain comparison excludes off-grid points. Outside this comparison,
refinement is enabled when adjacent observations bracket the accuracy boundary.

\section{Failure Handling}
\label{sec:supp-failures}
Table~\ref{tab:failures} summarizes the recorded response to each failure.

\begin{table*}[!t]
\centering\footnotesize
\caption{Failure and resume rules. Missing required measurements or backend records prevent a
policy from entering the feasible archive.}
\label{tab:failures}

\setlength{\tabcolsep}{5pt}
\begin{tabular}{@{}
>{\raggedright\arraybackslash}p{0.23\textwidth}
>{\raggedright\arraybackslash}p{0.42\textwidth}
>{\raggedright\arraybackslash}p{0.27\textwidth}@{}}
\toprule
Condition & Deterministic response & Comparison treatment \\\midrule
LLM timeout/malformed action & Record failure; emit a state-aware coverage action & Planner failure recorded; resolved policy may remain valid \\
Unsupported/schema-invalid action & Reject action; invoke deterministic fallback & Invalid action counted \\
Previously evaluated candidate & Exclude during resolution; select the next ranked untested policy & Deduplication recorded \\
Missing calibration, metric, or source & Save an incomplete record; do not mark the policy feasible & Policy is infeasible or incomplete \\
Kernel unavailable or fallback used & Fail when fallback is forbidden; record backend and reason & No deployment-performance result \\
Interrupted execution & Resume the append-only record; revalidate saved rows & Completed candidates are not overwritten \\
Changed cached observation & Abort replay; report the inconsistency & Comparison remains invalid until resolved \\
\bottomrule
\end{tabular}
\end{table*}

\section{Runtime Measurement}
\label{sec:supp-runtime}
Compression installation and calibration lookup occur outside the timed region.
The harness performs three warmups followed by ten synchronized repetitions.
Prefill latency uses device-event measurement; peak device memory uses
the framework allocator specified in the comparison rules. The measurement
of time to first token (TTFT) includes the prefill forward pass and device-side
first-token selection; it excludes host tokenization and serving overhead.

TokenSpeed counter instrumentation is enabled for an untimed diagnostic forward.
The diagnostic returns a device tensor containing eligible and skipped tile counts, from which achieved prefill sparsity is calculated.
The timed run disables these counters so the reported latency does not include their counter-update cost.
A valid sparse-prefill result records the TokenSpeed backend, fallback
status, kernel-measured skip counts, positive eligible tiles, and the latency
sample vector.

\begin{figure}[t]
\centering
\includegraphics[width=\columnwidth]{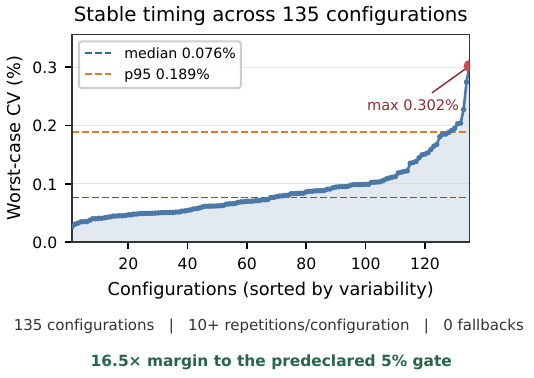}
\caption{Timing repeatability across 135 Qwen3-8B 32K configurations on MI350X. The curve
shows configurations sorted by the larger of their prefill and TTFT
coefficients of variation (CVs). The maximum is 0.302\%; no fallback occurs.}
\label{fig:runtime-repeatability}
\end{figure}

Decode policies use a reference implementation to evaluate task accuracy.
Their decode latency and derived throughput are excluded from deployment-performance claims.
Evaluation-loop wall time is diagnostic; deployment latency uses device timing.
Figure~\ref{fig:runtime-repeatability} shows the timing repeatability across all 135 prefill configurations.

\section{Search Comparison Rules}
\label{sec:supp-comparison}
The primary Qwen3-8B 32K comparison uses five seeds and budgets of $\{10,20,40,80,120\}$.
The budget unit is a distinct policy evaluation. A repeated proposal returns the
stored measurement at no cost. MOTPE and NSGA-II run until they reach the
budget or 3,000 proposals; a run that stops proposing new policies keeps its
archive for the remaining budget. All lower checkpoints are prefixes of the
same seed trajectory. Tables~\ref{tab:search-diagnostics},
\ref{tab:profile-recovery-all-budgets}, \ref{tab:transfer}, and~\ref{tab:gptoss-details}
and Figure~\ref{fig:objective-sensitivity} report MOTPE as Optuna runs it
natively, with repeated proposals counted against the budget, and label it
``MOTPE (native)''.

\paragraph{Random Search.}
Uniform sampling without replacement from the exact policy IDs.

\paragraph{MOTPE.}
The multi-objective tree-structured Parzen estimator (MOTPE) uses Optuna's
\texttt{TPESampler} with \texttt{n\_startup\_trials=10},
\texttt{n\_ei\_candidates=24}, \texttt{multivariate=False},
\texttt{group=False}, and \texttt{constant\_liar=True}.
Constraints are attached to trials; repeated proposals receive the stored
values. Under the distinct-evaluation budget, MOTPE evaluates 66--75 distinct
policies within 3,000 proposals in the primary study.
The grouped-multivariate ablation changes only two flags:
\texttt{multivariate=True} and \texttt{group=True}.

\paragraph{NSGA-II.}
NSGA-II uses Optuna's \texttt{NSGAIISampler} with \texttt{population\_size=50},
uniform crossover with probability 0.9, \texttt{swapping\_prob=0.5}, default
mutation, and the same ten paired startup policies; constraints are attached to
trials. Each
primary-study run reaches 120 distinct evaluations within 151--224 proposals.

\paragraph{OPRO.}
For optimization by prompting (OPRO), GPT-4.1-mini begins after the same ten
paired seeded-uniform startup policies and proposes
one randomized policy ID per step using temperature 0.2 and a strict
single-policy-ID JSON schema. The meta-prompt contains the public 333-policy domain,
the top 20 unique evaluated policy--score pairs, and the complete list of
evaluated policy IDs. Following OPRO, it requests a new solution different from
prior solutions. The scalar is a feasibility-first logistic transform of the
equal-weight mean of the three normalized objective losses; infeasible
policies receive a negative violation score. The model receives no objective
vector, Pareto state, coverage diagnostic, or unevaluated measurement. Repeated
proposals return stored measurements and count against its 120 or 64
proposals. The completed
runs use 550 optimizer calls after startup; all responses pass the strict schema on
their first attempt.

\paragraph{\system.}
The trajectory follows the append order of completed benchmark records. Each
candidate maps to one fixed-domain signature; out-of-domain and failed records
are rejected.
Each feedback step uses one phase-and-intent call. Deterministic code ranks the
legal, untested domain, selects up to $k_{\mathrm{fb}}$ policies, and records
their resolution traces before execution. The evaluator supplies measurements
and feasibility labels, and oracle labels are added during post-search analysis.
The representative run finds one of the four oracle policies by evaluation
30 and all four by evaluation 44. It reaches nearly the full oracle
hypervolume before recovering the complete frontier, illustrating why
policy coverage remains informative after the hypervolume curve flattens.

\begin{table}[t]
\centering\footnotesize
\caption{Interface reliability across five Qwen3-8B 32K runs per setting.
Accepted output counts policy evaluations guided by a valid LLM response.
Table~\ref{tab:planner-efficiency-main} reports costs and search outcomes.}
\label{tab:planner-efficiency}
\setlength{\tabcolsep}{3pt}
\begin{tabular}{@{}lrr@{}}\toprule
Controller & \shortstack{Evaluations using\\accepted output} & \shortstack{Fallback\\evaluations} \\\midrule
ACO (1 evaluation/call) & 600/600 & 0 \\
ACO (4 evaluations/call) & 600/600 & 0 \\
Direct Policy & 515/600 & 85 \\
\bottomrule
\end{tabular}
\end{table}

\subsection{Feedback Interval and Matched Rules Study}
\label{sec:supp-planner-efficiency}
The final planner receives only measured search state and emits a phase, goal,
focus axes, selection intent, and optional measured reference. Deterministic
code then ranks the legal, untested domain. Each LLM call guides the selection
of $k_{\mathrm{fb}}\in\{1,4\}$ distinct candidate policies, which are evaluated
before the next call. Both settings recover all four oracle Pareto policies in
every completed run and reach zero final hypervolume regret. Guiding four
candidate evaluations per LLM call reduces planner calls from 600 to 150.

Direct Policy asks the same model for an exact candidate policy and allows up to
three attempts per evaluation. Its prompt includes public compatibility rules
and previously evaluated configurations; retries include the rejected response
and a specific validation error. Across five runs, 515 of 600 evaluations use
accepted LLM outputs, and 85 use the deterministic untested-policy fallback
(Table~\ref{tab:planner-efficiency}).
The controller makes 1,027 calls and logs 28.07 million tokens, recovering
1.6 of the four oracle Pareto policies on average.

The Matched Rules controller replaces the LLM phase-and-intent action with fixed
state-aware rules. Deterministic ranking, feedback interval
$k_{\mathrm{fb}}=4$, measured state, seeds, and proposal budgets remain fixed.
Every run evaluates 120 distinct policies. The audit records API usage,
selected policy IDs, and per-seed trajectories.
The paired coverage-AUC interval uses 10,000 bootstrap resamples of the five
seed pairs.

\paragraph{Additional controls and optimizers.}
The randomized planner samples valid phase-and-intent actions while retaining
ACO's resolver and four-policy feedback interval.
Table~\ref{tab:additional-controls} compares \system with both controls and
with the two Optuna optimizers under the distinct-evaluation budget.

\begin{table*}[tb]
\centering\footnotesize
\caption{Qwen3-8B 32K comparison over 120 distinct evaluations across five
seeds. Coverage is the mean fraction of the four oracle Pareto policies
recovered; AUC averages coverage over evaluations 1--120, carrying a stopped
run's archive forward. Near-optimal counts feasible policies within 5\% of an
oracle Pareto policy on every objective (77 of 333) at 120 distinct evaluations.
Differences are \system with four candidates per update minus the listed
method, with 95\% paired bootstrap intervals from 10,000 resamples.}
\label{tab:additional-controls}
\setlength{\tabcolsep}{4pt}
\begin{tabular}{@{}lrrrlrl@{}}\toprule
Method & \shortstack{Coverage\\(\%) $\uparrow$} & Complete & AUC $\uparrow$ & \shortstack{\system $-$ method\\AUC} & \shortstack{Near-\\optimal $\uparrow$} & \shortstack{\system $-$ method\\near-optimal} \\\midrule
\system & 100 & 5/5 & 0.558 & --- & 48.0 & --- \\
Matched Rules & 60 & 1/5 & 0.341 & 0.217 [0.071, 0.425] & 42.2 & 5.8 [$-3.6$, 15.4] \\
Randomized Planner & 95 & 4/5 & 0.382 & 0.176 [$-0.001$, 0.353] & 38.8 & 9.2 [1.8, 14.0] \\
NSGA-II & 85 & 3/5 & 0.410 & 0.149 [$-0.012$, 0.296] & 40.2 & 7.8 [3.8, 12.0] \\
MOTPE & 100 & 5/5 & 0.738 & $-0.180$ [$-0.226$, $-0.126$] & 32.6 & 15.4 [9.0, 21.0] \\\bottomrule
\end{tabular}
\end{table*}

\paragraph{Hash Selection.}
Recorded as Fallback Only in the logs, this control disables the LLM call and uses the exact deterministic
fallback over untested policies used by Direct Policy. At zero-based iteration
$t$, it selects the untested candidate with the minimum 256-bit secure hash
algorithm (SHA-256) value,
$\operatorname{SHA256}(\text{seed}:t:\text{candidate ID})$. The rule receives no
measurements or search-state feedback. It uses the same fixed seeds, 120-proposal
budget, oracle, checkpoints, and shared trajectory analyzer.

\section{Shared Analysis Procedure}
\label{sec:supp-analysis}
All methods use one analyzer. At each prefix, it checks the
comparison-specification hash and proposal sequence, applies numeric constraint
violations, constructs the feasible Pareto set, and computes exact hypervolume
in a linearly normalized minimization space.
In the primary study, oracle-policy recovery is the fraction of the four
oracle Pareto policy IDs observed by a method.
Hypervolume (HV) regret is oracle feasible hypervolume minus observed feasible hypervolume.

The comparison rules fix the normalization bounds and reference point before
baseline outcomes are inspected. Aggregation treats each seed as one trajectory
and uses a deterministic bootstrap confidence interval for the mean.
Normalization uses fixed bounds of 0-5000\,ms for TTFT and prefill latency and
0-64\,GiB for peak memory with reference coordinate 1.1 in each normalized
dimension. Aggregation uses 2,000 bootstrap draws with seed zero.

The deployment objectives are defined in Table~\ref{tab:motivation}. For the
primary Qwen3-8B 32K exact-policy recovery analysis, each resulting target
identity is fixed across all methods and seeds.
Memory candidates within 0.01~GiB of the minimum are treated as equivalent;
remaining ties use prefill latency, memory, and then candidate ID. A seed recovers the policy for an objective at
budget $B$ only when that exact candidate ID occurs within its first $B$
evaluations. We report two-sided 95\% Wilson score intervals for these
binomial seed frequencies rather than bootstrap intervals.

\section{Complete-Front Recovery}
\label{sec:supp-complete-front}
Table~\ref{tab:complete-front} reports when each method first holds all four
oracle Pareto policies for Qwen3-8B at 32K. MOTPE completes this small frontier
earliest, in all five runs by evaluation 80; \system does so in three runs by
evaluation 80 and in all five by evaluation 120; no other method completes it in every run.
NSGA-II completes it in three runs and Matched Rules in one.

\begin{table*}[!t]
\centering\footnotesize
\caption{Complete-front recovery over 120 distinct evaluations for Qwen3-8B
at 32K using the MI350X-measured oracle. Complete-front entries are exact success counts over attempted
seeds. The final column reports
the number of completed runs reaching 95\% oracle hypervolume and the
Kaplan--Meier median evaluation. OPRO is shown over 120 proposals. One-shot LLM completed four of five
attempted runs. \system uses one candidate per update; Matched Rules
uses four. The comparison with both controllers using four appears in
Table~\ref{tab:planner-efficiency-main}.}
\label{tab:complete-front}

\setlength{\tabcolsep}{4pt}
\begin{tabular}{@{}lcccc@{}}
\toprule
Method & Complete front @40 & @80 & @120 &
\shortstack{Reached 95\% hypervolume;\\median evaluations $\downarrow$} \\
\midrule
\system & 0/5 & 3/5 & \textbf{5/5} &
5/5; \textbf{2} \\
Matched Rules & 0/5 & 0/5 & 1/5 & 5/5; 5 \\
Deterministic Planner & 0/5 & 0/5 & 0/5 & 5/5; 3 \\
MOTPE & \textbf{1/5} & \textbf{5/5} & \textbf{5/5} & 5/5; 5 \\
NSGA-II & 0/5 & 0/5 & 3/5 & 5/5; 5 \\
Random Search & 0/5 & 0/5 & 0/5 & 5/5; 3 \\
One-shot LLM & 0/5 & 0/5 & 0/5 & 4/4; 3 \\
OPRO & 0/5 & 0/5 & 0/5 & 5/5; 5 \\
Hash Selection & 0/5 & 0/5 & 0/5 & 5/5; 5 \\
\bottomrule
\end{tabular}
\end{table*}

\section{Secondary Search Diagnostics}
\label{sec:supp-diagnostics}
Table~\ref{tab:search-diagnostics} reports two descriptive diagnostics omitted
from the primary comparison table. Productive-proposal rate is the number of
unique feasible policies divided by 120 proposals. Final observed
Pareto-set size is the number of nondominated feasible policy IDs within a
run under the three fixed objectives. Frontier coverage measures recovery
of oracle trade-offs; hypervolume regret measures the remaining gap in
objective-space volume.

\begin{table}[t]
\centering\footnotesize
\caption{Secondary search diagnostics for Qwen3-8B at 32K using the
MI350X-measured oracle at 120 proposals. Entries are
means with 95\% bootstrap confidence intervals across completed runs. Run
counts are recorded in the audit.}
\label{tab:search-diagnostics}

\setlength{\tabcolsep}{3pt}
\begin{tabular}{@{}lcc@{}}
\toprule
Method & \shortstack{Productive proposals\\(\%) $\uparrow$} & \shortstack{Final observed\\Pareto size} \\
\midrule
\system{} & \textbf{70.8} [63.5,79.7] & 4.0 [4.0,4.0] \\
Deterministic Planner & 54.0 [53.7,54.2] & 3.2 [2.4,4.0] \\
MOTPE (native) & 23.7 [20.8,25.7] & 3.8 [3.2,4.4] \\
Random Search & 56.8 [54.8,59.2] & 4.8 [4.2,5.4] \\
One-shot LLM & 53.5 [51.3,55.4] & 5.0 [4.0,6.0] \\
OPRO & 33.2 [29.2,37.5] & 3.8 [3.2,4.4] \\
\bottomrule
\end{tabular}
\end{table}

\section{Recovery of Policies for Different Deployment Objectives}
\label{sec:supp-profile-recovery}
\begin{table*}[!t]
\centering\footnotesize
\caption{Recovery of Qwen3-8B 32K policies selected from the MI350X-measured oracle for each deployment objective at every predeclared budget. Each entry is exact-policy recovery frequency across seeds with a two-sided 95\% Wilson interval.}
\label{tab:profile-recovery-all-budgets}

\setlength{\tabcolsep}{3.2pt}
\begin{tabular}{@{}llccccc@{}}\toprule
Method & Objective & 10 & 20 & 40 & 80 & 120 \\\midrule
ACO & Latency first & 0\% [0, 43] & 0\% [0, 43] & 20\% [4, 62] & 80\% [38, 96] & 100\% [57, 100] \\
 & Memory first & 0\% [0, 43] & 0\% [0, 43] & 0\% [0, 43] & 80\% [38, 96] & 100\% [57, 100] \\
 & Quality first & 0\% [0, 43] & 0\% [0, 43] & 0\% [0, 43] & 0\% [0, 43] & 0\% [0, 43] \\
\addlinespace
Deterministic Planner & Latency first & 0\% [0, 43] & 0\% [0, 43] & 40\% [12, 77] & 40\% [12, 77] & 100\% [57, 100] \\
 & Memory first & 0\% [0, 43] & 0\% [0, 43] & 0\% [0, 43] & 0\% [0, 43] & 0\% [0, 43] \\
 & Quality first & 0\% [0, 43] & 0\% [0, 43] & 0\% [0, 43] & 0\% [0, 43] & 0\% [0, 43] \\
\addlinespace
MOTPE (native) & Latency first & 20\% [4, 62] & 20\% [4, 62] & 20\% [4, 62] & 20\% [4, 62] & 40\% [12, 77] \\
 & Memory first & 0\% [0, 43] & 100\% [57, 100] & 100\% [57, 100] & 100\% [57, 100] & 100\% [57, 100] \\
 & Quality first & 0\% [0, 43] & 0\% [0, 43] & 0\% [0, 43] & 0\% [0, 43] & 0\% [0, 43] \\
\addlinespace
Random Search & Latency first & 0\% [0, 43] & 0\% [0, 43] & 0\% [0, 43] & 0\% [0, 43] & 0\% [0, 43] \\
 & Memory first & 0\% [0, 43] & 0\% [0, 43] & 0\% [0, 43] & 20\% [4, 62] & 20\% [4, 62] \\
 & Quality first & 0\% [0, 43] & 0\% [0, 43] & 0\% [0, 43] & 0\% [0, 43] & 20\% [4, 62] \\
\addlinespace
One-shot LLM ($n=4$) & Latency first & 0\% [0, 49] & 25\% [5, 70] & 25\% [5, 70] & 25\% [5, 70] & 25\% [5, 70] \\
 & Memory first & 25\% [5, 70] & 25\% [5, 70] & 25\% [5, 70] & 25\% [5, 70] & 25\% [5, 70] \\
 & Quality first & 0\% [0, 49] & 0\% [0, 49] & 25\% [5, 70] & 25\% [5, 70] & 25\% [5, 70] \\
\addlinespace
OPRO & Latency first & 20\% [4, 62] & 20\% [4, 62] & 20\% [4, 62] & 20\% [4, 62] & 20\% [4, 62] \\
 & Memory first & 0\% [0, 43] & 20\% [4, 62] & 40\% [12, 77] & 40\% [12, 77] & 40\% [12, 77] \\
 & Quality first & 0\% [0, 43] & 0\% [0, 43] & 0\% [0, 43] & 0\% [0, 43] & 0\% [0, 43] \\
\bottomrule
\end{tabular}
\end{table*}

Table~\ref{tab:profile-recovery-all-budgets} reports how often each method recovers each objective's policy at every budget. This analysis includes all three deployment objectives from the main
comparison. Quality first denotes maximum validation accuracy under the
20~GiB memory limit. Recovery cannot decrease within a seed because each larger budget
extends the same ordered archive. At 120 evaluations, \system{} recovers the
latency-first and memory-first policies in every seed, but never recovers the
quality-first policy. Deterministic search always recovers latency first and
never recovers the other two. OPRO recovers the latency-, memory-, and
quality-first policies in 20\%, 40\%, and 0\% of seeds, respectively. No method
reliably recovers quality first because validation accuracy is a feasibility
constraint rather than a search objective. A broader feasible archive provides
more choices when deployment priorities change, but it does not guarantee the most accurate policy
under a memory cap.

\section{Implementation and Audit}
\label{sec:supp-audit}
\system{} is implemented in Python with Pydantic schemas and registries for
compression methods and backends. Run manifests record the implementation and
software revisions together with the planner configuration.

The comparison audit checks that every method uses the same oracle fingerprint,
objectives, normalization bounds, hypervolume reference point, proposal
budgets, proposal checkpoints, and accounting rules. Conventional and
controller runs may have different specification hashes only for
method-specific fields. Any difference in a shared field invalidates the
comparison. Append-only resume revalidates candidate identities and observation
hashes; any mismatch stops the run.

Across the five primary \system runs with one candidate per call, all 600 phase-and-intent responses pass
schema validation on the first attempt. The resolver selects 600 legal
policies, each unique within its run, without invoking fallback. Every decision
records the action, ranked legal domain, selected policy ID, and tie-breaking
outcome.

The Direct Policy results use five fresh runs after correcting its output
schema and retry feedback. Rank and sparsity values are represented as decimal
strings and converted numerically for policy matching; a preliminary check
found that the earlier numeric-enum schema mishandled zero values.
The rerun preserves the oracle, seeds, planner model, temperature, proposal
budget, and retry limit. The audit verifies 120 distinct evaluations per run,
checks accepted proposals and fallback selections, and recomputes search
metrics from the recorded trajectories. The earlier runs are retained for
reproducibility and are excluded from the reported comparison.

The one-shot baseline was attempted with the full seed set. Four runs returned
120 distinct policy IDs and produced complete trajectories. In the remaining
attempt, all three format attempts repeated policy IDs, so the run produced no
valid trajectory. Aggregates use only the completed trajectories.

Across the completed runs, OPRO repeated 237 of 600 proposals. The
analysis retains these repeats and assigns their cached oracle observations.

All Hash Selection runs completed 120 distinct proposals. Their policy IDs
and per-seed trajectories are included in the audit records.

\section{Off-Grid Boundary Refinement}
\label{sec:supp-offgrid}
This experiment changes only the requested prefill sparsity. It fixes the
quantization artifact, low-rank ratio, BLASST stage, layer placement, workload,
calibration artifact, and backend. The selected branch uses INT4-AWQ, a 0.25
low-rank ratio, prefill-only BLASST, and layers 0--11. On the measured grid,
target 0.50 is feasible and target 0.75 is infeasible under the 10\% relative
accuracy-loss limit.

The planner receives these measurements and may select boundary refinement. It
does not emit a sparsity value. Given feasible lower endpoint $\rho_f$ and
infeasible upper endpoint $\rho_i$, the deterministic resolver proposes
\begin{equation}
\rho_{\mathrm{next}}=\frac{\rho_f+\rho_i}{2}.
\end{equation}
For this one-step demonstration, the resolver evaluates the midpoint once.
The same rule can update the matching endpoint for further iterations
without retesting earlier targets.

Table~\ref{tab:offgrid} reports the three measured candidates. The
midpoint remains feasible and increases achieved tile skipping relative
to the feasible grid anchor. Off-grid candidates use
the fixed 100-example LongBench-v2 validation split
and the 32K TokenSpeed timing protocol. The record includes the planner
response, feasibility bracket, generated target, calibration identity, kernel
counters, timing samples, and fallback status. These candidates are analyzed
separately from the 333-policy comparison. The off-grid row uses the TokenSpeed
backend and passes the same evidence checks.

\begin{table}[tb]
\centering\footnotesize
\caption{One-step off-grid BLASST refinement on MI350X. Prefill is normalized
to the dense FP16 reference for Qwen3-8B at 32K (dense = 1).
Precision, low-rank ratio,
inference stage, and layer placement remain fixed. Accuracy is measured on the
validation set; the requested target and achieved tile skipping are distinct.}
\label{tab:offgrid}

\setlength{\tabcolsep}{3pt}
\begin{tabular}{@{}lrrrr@{}}\toprule
Candidate & Target & Accuracy & Tile skip & \shortstack{Prefill /\\dense $\downarrow$} \\\midrule
Feasible grid anchor & 0.50 & 37.0\% & 42.4\% & 1.124 \\
\shortstack[l]{Resolver-selected\\midpoint} & 0.625 & 38.0\% & 52.8\% & 1.022 \\
Infeasible grid anchor & 0.75 & 33.0\% & 66.4\% & 1.110 \\
\bottomrule
\end{tabular}
\end{table}

\section{Selected Policies and Held-Out Results}
\label{sec:supp-heldout}
\begin{table*}[!b]
\centering\footnotesize
\caption{Held-out accuracy for Qwen3-8B at 32K on MI350X: dense, the final \system policy, and two oracle-derived deployment policies selected using validation and hardware results before testing. Passing requires at least 26.13\% accuracy (at most 10\% relative loss from dense). Brackets show 95\% confidence intervals; lower relative loss is better.}
\label{tab:heldout}

\setlength{\tabcolsep}{5pt}
\renewcommand{\arraystretch}{1.10}
\begin{tabular}{@{}>{\raggedright\arraybackslash}p{0.12\textwidth}>{\raggedright\arraybackslash}p{0.32\textwidth}rrrc@{}}\toprule
Objective & Policy & Correct & Accuracy (95\% interval) & Rel. loss $\downarrow$ & \shortstack{Observed\\pass} \\\midrule
Reference & Dense FP16 & 117/403 & 29.03\% [24.82, 33.65] & 0.00\% & --- \\
Final policy / Memory first & Dense INT4 & 118/403 & 29.28\% [25.05, 33.90] & $-0.85$\% & Yes \\
Latency first & FP16; BLASST prefill 75\%; all layers & 123/403 & 30.52\% [26.23, 35.18] & $-5.13$\% & Yes \\
Validation accuracy first & INT4; low rank 50\%; BLASST prefill 50\%; late layers & 113/403 & 28.04\% [23.88, 32.62] & 3.42\% & Yes \\
\bottomrule
\end{tabular}
\end{table*}

In the primary Qwen study, the final-policy rule selects dense INT4 in every \system run. This policy has
a single held-out evaluation on 403 examples, scoring 118/403. Memory first selects the
same dense INT4 policy. The latency- and quality-first policies from the
complete measured domain were fixed from validation and hardware results before
held-out evaluation.
The latency-first policy scores 123/403 and the quality-first policy scores
113/403; both pass the 10\% relative accuracy-loss limit without backend
fallback. Table~\ref{tab:heldout} reports their confidence intervals.

For Qwen3-8B at 32K, paired bootstrap intervals support the 10\%
accuracy-loss constraint for the final dense-INT4 and latency-first policies.
The quality-first interval includes losses above 10\%.
We compute exploratory, policy-specific 95\% percentile intervals from
20,000 bootstrap resamples of the 403 paired predictions. The accuracy margin
is $p_{\mathrm{compressed}}-0.9p_{\mathrm{dense}}$; nonnegative values satisfy
the constraint (Table~\ref{tab:supp-paired-quality}).

\begin{table}[t]
\centering\footnotesize
\caption{Paired quality uncertainty for Qwen3-8B at 32K. Accuracy margins
and interval bounds are in percentage points. Positive margins satisfy
the 10\% loss constraint; intervals crossing zero are inconclusive.}
\label{tab:supp-paired-quality}
\setlength{\tabcolsep}{3pt}
\begin{tabular}{@{}lrr@{}}\toprule
Policy & Accuracy margin & 95\% paired interval \\\midrule
Final / Memory first & 3.15 & [0.12, 6.25] \\
Latency first & 4.39 & [1.91, 6.97] \\
Validation accuracy first & 1.91 & [$-0.89$, 4.71] \\
\bottomrule
\end{tabular}
\end{table}

\section{Objective Sensitivity}
\label{sec:supp-objective-sensitivity}
\begin{figure}[t]
\centering
\includegraphics[width=\columnwidth]{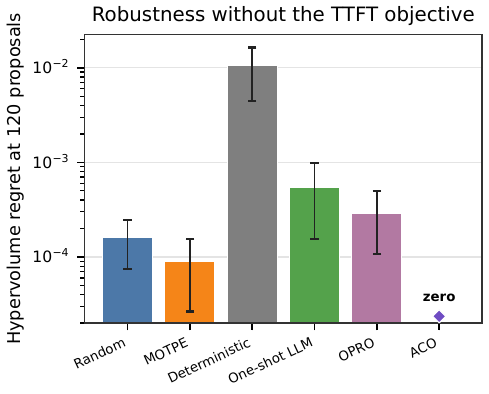}
\caption{Qwen3-8B 32K hypervolume regret using the MI350X-measured oracle at 120 proposals after removing TTFT. Bars are
means and error bars are 95\% bootstrap confidence intervals. MOTPE is run natively.}
\label{fig:objective-sensitivity}
\end{figure}

The main comparison includes both TTFT and prefill latency.
Figure~\ref{fig:objective-sensitivity} recomputes hypervolume using
only prefill latency and peak memory. The Pearson correlation between TTFT and
prefill latency exceeds 0.9999. The two-objective oracle still contains
four policies. At 120 proposals, mean regret ($\times10^{-4}$) is 1.60 for
Random Search, 0.91 for MOTPE (native), 105.88 for the deterministic planner, 5.38 for
one-shot LLM, 2.85 for OPRO, and 0.00 for \system.
Removing TTFT from final policy selection leaves \system's dense-INT4
choice unchanged in all five batch-four runs at 120 proposals.

\begin{figure*}[t]
\centering
\includegraphics[width=0.94\textwidth]{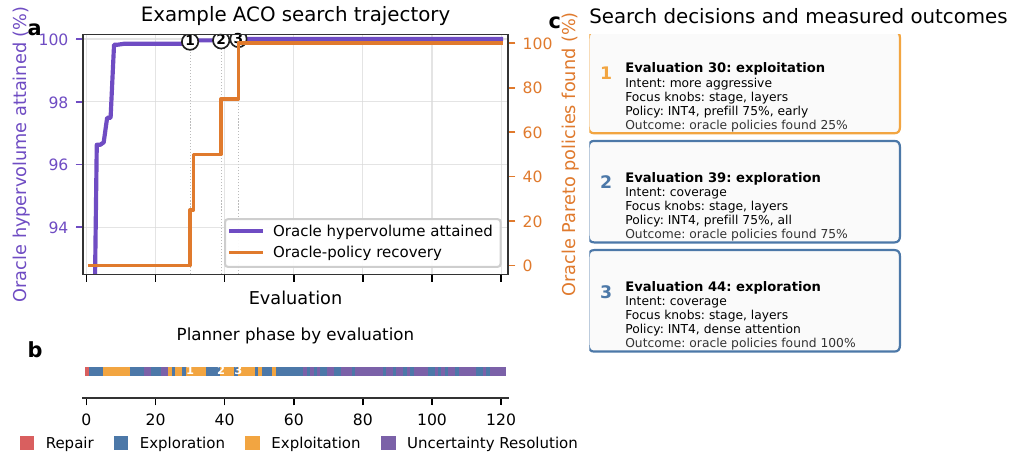}
\caption{Representative \system trajectory for Qwen3-8B at 32K using the MI350X-measured oracle. The curves and phase strip
show all 120 evaluations. The numbered examples connect three recorded
planner actions to the resolved policy and measured result. Oracle-policy labels
were added after the search.}
\label{fig:trajectory}
\end{figure*}

\begin{figure*}[t!]\centering
\includegraphics[width=0.82\textwidth]{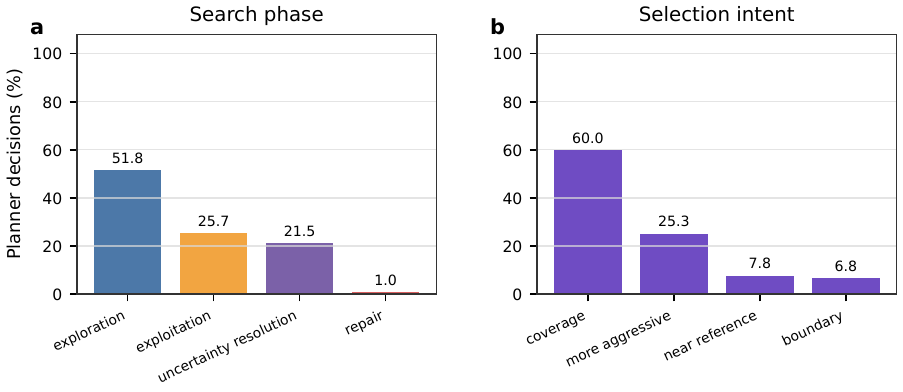}
\caption{Search phases and selection intents across 600 evaluations for
Qwen3-8B at 32K using the MI350X-measured oracle.}
\label{fig:controller-behavior}
\end{figure*}

\section{Representative Search Trace}
\label{sec:supp-trace}
All \system runs have zero final hypervolume regret, so the fixed
median-final-regret rule with seed-order tie breaking selects seed 3.
Figure~\ref{fig:trajectory} shows the complete trajectory. The curves use all
120 evaluations. The three numbered milestones illustrate recorded
decisions; aggregate outcomes are reported separately. Oracle labels were added
during post-search analysis.

\section{Observed Controller Behavior}
\label{sec:supp-controller}
Figure~\ref{fig:controller-behavior} summarizes every phase and intent selected
across the complete \system trajectories.

\begin{table*}[!t]
\centering\footnotesize
\caption{Full-domain transfer for Qwen3-8B and Llama-3-8B at 8K using MI350X-measured oracles at 120 proposals. Each panel uses the same 333-policy domain, 10\% relative accuracy-loss limit, and ten attempted seeds. Objective coverage groups frontier policies with identical measurements; exact-policy coverage counts policy IDs separately. HV / oracle is the percentage of oracle hypervolume recovered. Complete and prefill-optimum columns give success rates over completed runs.}
\label{tab:transfer}

\setlength{\tabcolsep}{2.3pt}
\begin{tabular}{@{}lrrrrrrrrrr@{}}
\toprule
Method & \shortstack{Valid\\runs} & \shortstack{HV /\\oracle $\uparrow$} & \shortstack{Regret\\($10^{-3}$) $\downarrow$} & \shortstack{Objective\\coverage\\(\%) $\uparrow$} & \shortstack{Objective\\complete $\uparrow$} & \shortstack{Exact-policy\\coverage\\(\%) $\uparrow$} & \shortstack{Exact-policy\\complete $\uparrow$} & \shortstack{Prefill\\optimum $\uparrow$} & \shortstack{Feasible\\policies $\uparrow$} & \shortstack{Duplicate\\rate $\downarrow$} \\
\midrule
\multicolumn{11}{l}{\textit{Qwen3-8B, 8K}} \\
\system & 10/10 & 97.4\% & 27.91 & 80.0 & 40\% & 80.0 & 40\% & 100\% & 53.9 & 0.0\% \\
Matched Rules & 10/10 & 97.4\% & 28.31 & 76.7 & 30\% & 76.7 & 30\% & 100\% & 51.9 & 0.0\% \\
Deterministic Planner & 10/10 & 98.0\% & 21.23 & 66.7 & 0\% & 66.7 & 0\% & 100\% & 61.4 & 0.0\% \\
MOTPE (native) & 10/10 & 96.9\% & 33.85 & 33.3 & 0\% & 33.3 & 0\% & 20\% & 18.1 & 61.3\% \\
Random Search & 10/10 & 99.4\% & 5.97 & 16.7 & 0\% & 16.7 & 0\% & 50\% & 36.9 & 0.0\% \\
One-shot LLM & 9/10 & 99.7\% & 3.58 & 55.6 & 11\% & 55.6 & 11\% & 22\% & 36.0 & 0.0\% \\
OPRO & 10/10 & 98.3\% & 18.65 & 13.3 & 0\% & 13.3 & 0\% & 10\% & 22.6 & 40.8\% \\
Hash Selection & 10/10 & 99.5\% & 5.40 & 36.7 & 0\% & 36.7 & 0\% & 40\% & 35.8 & 0.0\% \\
\midrule
\multicolumn{11}{l}{\textit{Llama-3-8B, 8K}} \\
\system & 10/10 & 100.0\% & 0.00 & 97.0 & 70\% & 97.3 & 60\% & 100\% & 112.2 & 0.0\% \\
Matched Rules & 10/10 & 100.0\% & 0.00 & 97.0 & 70\% & 86.5 & 10\% & 100\% & 113.0 & 0.0\% \\
Deterministic Planner & 10/10 & 100.0\% & 0.00 & 60.0 & 0\% & 23.1 & 0\% & 100\% & 104.0 & 0.0\% \\
MOTPE (native) & 10/10 & 99.9\% & 0.58 & 67.0 & 0\% & 41.5 & 0\% & 40\% & 52.6 & 51.5\% \\
Random Search & 10/10 & 99.9\% & 0.71 & 61.0 & 0\% & 38.8 & 0\% & 50\% & 101.9 & 0.0\% \\
One-shot LLM & 8/10 & 99.9\% & 0.76 & 57.5 & 0\% & 32.7 & 0\% & 0\% & 101.9 & 0.0\% \\
OPRO & 10/10 & 99.9\% & 1.42 & 39.0 & 0\% & 19.6 & 0\% & 10\% & 61.1 & 40.4\% \\
Hash Selection & 10/10 & 99.9\% & 0.88 & 54.0 & 0\% & 35.8 & 0\% & 40\% & 101.8 & 0.0\% \\
\bottomrule
\end{tabular}
\end{table*}

\section{Paired Intervals Across Settings}
\label{sec:supp-cross-intervals}
Table~\ref{tab:cross-intervals} gives the paired differences behind
Table~\ref{tab:cross-setting} and the primary study for every method and setting.

\begin{table*}[!tb]
\centering\footnotesize
\caption{\system minus each method, mean paired difference over seeds with 95\% percentile-bootstrap intervals. Qwen 32K uses five seeds and \system with four candidates per update; the other settings use ten seeds. MOTPE is charged only for distinct evaluations. Near-front coverage is the fraction of feasible policies within 5\% of some oracle Pareto policy on every objective that a method evaluates. One-shot LLM completed four of five Qwen 32K runs and has no paired entry there.}
\label{tab:cross-intervals}
\setlength{\tabcolsep}{2pt}
\begin{tabular}{@{}lccccc@{}}
\toprule
Method & Qwen 32K & Qwen 8K & Llama 8K & GPT-OSS 8K & GPT-OSS 32K \\
\midrule
\multicolumn{6}{@{}l}{\textit{Objective-front coverage (percentage points)}} \\
Matched Rules & +40.0 [+15.0, +70.0] & +3.3 [+0.0, +10.0] & +0.0 [$-$5.0, +5.0] & +13.3 [+3.3, +23.3] & $-$10.0 [$-$30.0, +10.0] \\
Deterministic Planner & +70.0 [+60.0, +75.0] & +13.3 [+3.3, +23.3] & +37.0 [+34.0, +40.0] & +10.0 [+0.0, +20.0] & +0.0 [$-$25.0, +25.0] \\
MOTPE & +0.0 [+0.0, +0.0] & +26.7 [+13.3, +43.3] & +5.0 [$-$1.0, +12.0] & +3.3 [$-$6.7, +13.3] & $-$30.0 [$-$45.0, $-$15.0] \\
Random Search & +65.0 [+40.0, +85.0] & +63.3 [+43.3, +83.3] & +36.0 [+29.0, +44.0] & +20.0 [+6.7, +33.3] & +30.0 [+5.0, +55.0] \\
One-shot LLM & --- & +25.9 [+0.0, +51.9] & +38.8 [+28.7, +52.5] & +36.7 [+16.7, +53.3] & +15.0 [$-$15.0, +40.0] \\
OPRO & +75.0 [+55.0, +95.0] & +66.7 [+50.0, +83.3] & +58.0 [+49.0, +67.0] & +40.0 [+20.0, +60.0] & +30.0 [+5.0, +55.0] \\
Hash Selection & +40.0 [+30.0, +50.0] & +43.3 [+23.3, +63.3] & +43.0 [+36.0, +50.0] & +40.0 [+16.7, +63.3] & +0.0 [$-$25.0, +25.0] \\
\midrule
\multicolumn{6}{@{}l}{\textit{Feasible policies found}} \\
Matched Rules & +2.4 [$-$4.6, +10.4] & +2.0 [$-$0.5, +4.2] & $-$0.8 [$-$2.2, +0.6] & +0.5 [$-$1.0, +2.0] & $-$1.1 [$-$3.2, +1.3] \\
Deterministic Planner & +16.4 [+10.6, +20.2] & $-$7.5 [$-$10.5, $-$4.2] & +8.2 [+6.6, +9.7] & +1.5 [$-$0.7, +3.6] & $-$0.4 [$-$3.2, +2.3] \\
MOTPE & +31.8 [+27.6, +36.0] & +26.8 [+23.4, +30.2] & +5.8 [+2.3, +9.8] & +6.8 [+4.6, +9.3] & +5.8 [+4.0, +7.7] \\
Random Search & +13.0 [+4.0, +19.2] & +17.0 [+12.0, +21.8] & +10.3 [+7.1, +13.5] & $-$1.5 [$-$3.4, +0.3] & +0.8 [$-$0.6, +2.3] \\
One-shot LLM & --- & +18.4 [+15.3, +21.2] & +10.1 [+7.2, +13.2] & +0.7 [$-$1.1, +2.5] & +2.7 [+0.0, +5.5] \\
OPRO & +41.4 [+34.2, +48.6] & +31.3 [+27.0, +35.1] & +51.1 [+44.8, +57.3] & +10.2 [+8.2, +12.3] & +7.1 [+4.6, +9.8] \\
Hash Selection & +12.6 [+7.6, +17.6] & +18.1 [+13.5, +22.9] & +10.4 [+7.7, +12.9] & +1.3 [+0.4, +2.3] & +2.2 [+0.4, +4.2] \\
\midrule
\multicolumn{6}{@{}l}{\textit{Near-front coverage within 5\% (percentage points)}} \\
Matched Rules & +7.5 [$-$4.7, +20.0] & +3.9 [+1.1, +7.1] & +2.9 [+0.6, +5.0] & +0.7 [$-$1.4, +2.9] & $-$2.6 [$-$7.6, +3.1] \\
Deterministic Planner & +10.4 [+1.0, +16.4] & $-$19.5 [$-$22.6, $-$15.5] & +29.8 [+28.3, +31.2] & +2.2 [$-$1.0, +5.2] & $-$1.0 [$-$7.6, +5.5] \\
MOTPE & +20.0 [+11.7, +27.3] & +37.4 [+31.8, +42.1] & +7.9 [+5.4, +10.7] & +9.9 [+6.7, +13.5] & +13.8 [+9.5, +18.3] \\
Random Search & +27.0 [+18.4, +33.2] & +33.9 [+29.2, +38.9] & +23.3 [+21.4, +25.2] & $-$2.2 [$-$4.9, +0.4] & +1.9 [$-$1.4, +5.5] \\
One-shot LLM & --- & +37.7 [+33.6, +41.2] & +22.7 [+20.5, +25.0] & +1.0 [$-$1.6, +3.6] & +6.4 [+0.0, +13.1] \\
OPRO & +40.5 [+29.6, +50.6] & +48.7 [+43.2, +54.5] & +36.7 [+34.3, +39.3] & +14.8 [+11.9, +17.8] & +16.9 [+11.0, +23.3] \\
Hash Selection & +24.7 [+16.6, +30.4] & +27.6 [+20.8, +34.7] & +20.9 [+18.3, +22.8] & +1.9 [+0.6, +3.3] & +5.2 [+1.0, +10.0] \\
\bottomrule
\end{tabular}
\end{table*}

\section{Tested Scope}
\label{sec:supp-scope}
\subsection{Comparisons Across Models and Context Lengths}
We hold the 10\% relative quality-loss constraint, three objectives,
333-policy domain, and budget of 120 evaluations fixed while changing the
model. Both transfer oracles use batch size one and
exactly 8,192 input tokens on MI350X. The Qwen3-8B base checkpoint is revision
\texttt{b968826d...}, with FP8 revision \texttt{220b46e3...} and INT4-AWQ
revision \texttt{4da05a8e...}. The Meta-Llama-3-8B-Instruct base checkpoint is
revision \texttt{8afb486c...}; its FP8 and INT4-AWQ artifacts are the fixed
Quark 0.13 exports \texttt{local-quark-0.13-fp8} and
\texttt{local-quark-0.13-int4-awq-g128}. The same TokenSpeed revision,
warmups, repetitions, device-event timing, fallback rejection, and LongBench-v2
validation protocol used by the primary study are retained. Table~\ref{tab:transfer}
reports the ten-seed Qwen3-8B and Llama-3-8B results at 8K, with MOTPE run natively. Objective coverage
groups frontier policies with identical measured objective vectors, whereas
exact-ID coverage retains every candidate identity. Among the methods in
Table~\ref{tab:transfer}, \system has the highest
mean objective coverage across the two models and the highest exact-ID
coverage, and it recovers the measured-oracle prefill optimum in every
completed run. One-shot LLM completed 9/10 Qwen
runs and 8/10 Llama runs; the remaining attempts exceeded the predeclared
format limit and remain in the validity totals.

\subsection{GPT-OSS Model and Context Extension}
\label{sec:supp-gptoss}

\begin{table*}[!t]
\centering\footnotesize
\caption{GPT-OSS-20B results at 8K and 32K using MI350X-measured oracles at 64 proposals, ten completed seeds per
method and context. Coverage brackets are 95\% bootstrap intervals.
HV is feasible hypervolume; regret is its deficit from the oracle, scaled by
$10^3$. Complete counts runs recovering every objective-front point.
Small nonzero regrets are retained even when rounded HV values coincide.}
\label{tab:gptoss-details}
\setlength{\tabcolsep}{4pt}
\begin{tabular}{@{}llrrrrrr@{}}\toprule
Context & Method & Coverage (\%) $\uparrow$ & HV $\uparrow$ & Regret $\downarrow$ & Unique & Dup. (\%) & Complete \\\midrule
8K & \system & 76.7 [66.7,86.7] & 0.495078 & 0.00888 & 64.0 & 0.0 & 3/10 \\
& Matched Rules & 63.3 [53.3,73.3] & 0.495073 & 0.0133 & 64.0 & 0.0 & 1/10 \\
& Deterministic Planner & 66.7 [66.7,66.7] & 0.495087 & $4.13\!\times\!10^{-5}$ & 64.0 & 0.0 & 0/10 \\
& MOTPE (native) & 56.7 [43.3,70.0] & 0.495042 & 0.0449 & 27.5 & 57.0 & 1/10 \\
& Random Search & 56.7 [40.0,73.3] & 0.495073 & 0.0134 & 64.0 & 0.0 & 1/10 \\
& One-shot LLM & 40.0 [26.7,56.7] & 0.495081 & 0.00563 & 64.0 & 0.0 & 1/10 \\
& OPRO & 36.7 [20.0,50.0] & 0.495062 & 0.0248 & 50.5 & 21.1 & 0/10 \\
& Hash Selection & 36.7 [20.0,53.3] & 0.495057 & 0.0299 & 64.0 & 0.0 & 1/10 \\\midrule
32K & \system & 70.0 [55.0,85.0] & 0.147141 & $7.55\!\times\!10^{-6}$ & 64.0 & 0.0 & 4/10 \\
& Matched Rules & 80.0 [65.0,95.0] & 0.147141 & $5.03\!\times\!10^{-6}$ & 64.0 & 0.0 & 6/10 \\
& Deterministic Planner & 70.0 [55.0,85.0] & 0.147141 & $7.55\!\times\!10^{-6}$ & 64.0 & 0.0 & 4/10 \\
& MOTPE (native) & 65.0 [50.0,80.0] & 0.140877 & 6.26 & 26.0 & 59.4 & 3/10 \\
& Random Search & 40.0 [20.0,65.0] & 0.147051 & 0.0896 & 64.0 & 0.0 & 2/10 \\
& One-shot LLM & 55.0 [35.0,75.0] & 0.147087 & 0.0542 & 64.0 & 0.0 & 3/10 \\
& OPRO & 40.0 [15.0,65.0] & 0.146885 & 0.256 & 51.9 & 18.9 & 2/10 \\
& Hash Selection & 70.0 [55.0,85.0] & 0.147141 & $7.55\!\times\!10^{-6}$ & 64.0 & 0.0 & 4/10 \\
\bottomrule
\end{tabular}
\end{table*}

\begin{table*}[!t]
\centering\footnotesize
\caption{GPT-OSS-20B held-out accuracy at 8K and 32K on MI350X. Intervals are two-sided 95\% Wilson
intervals over 403 examples. Relative loss uses the dense reference at the
same context. Prefill percentages are requested BLASST sparsity, followed by
the layers it applies to.}
\label{tab:gptoss-heldout-details}
\setlength{\tabcolsep}{5pt}
\begin{tabular}{@{}llrrrc@{}}\toprule
Context & Policy & Correct & Accuracy (95\% interval) & Rel. loss & Pass \\\midrule
8K & Dense BF16 & 129/403 & 32.01\% [27.64,36.72] & --- & --- \\
8K & Prefill 25\%; late & 125/403 & 31.02\% [26.70,35.69] & 3.10\% & Yes \\
8K & Low rank 25\%; prefill 50\%; middle & 113/403 & 28.04\% [23.88,32.62] & 12.40\% & No \\\midrule
32K & Dense BF16 & 117/403 & 29.03\% [24.82,33.65] & --- & --- \\
32K & Prefill 75\%; late & 113/403 & 28.04\% [23.88,32.62] & 3.42\% & Yes \\
\bottomrule
\end{tabular}
\end{table*}
The GPT-OSS-20B checkpoint is revision \texttt{6cee5e81...}. Released
microscaling 4-bit floating-point (MXFP4) weights are dequantized at load for
BF16 execution; all 111 candidates use
this same precision. The domain combines three low-rank removal ratios with the 37
structural policies from Appendix~\ref{sec:supp-domain}. Sparsity placement
applies to the twelve global-attention layers (zero-based indices
$1,3,\ldots,23$), divided into early, middle, and late groups of four;
sliding-window layers are unchanged. Calibration uses 128 examples from the
fixed 4K--32K RULER snapshots, retokenized for GPT-OSS. We retain the
100-validation/403-held-out LongBench-v2 split. Generation uses the native
chat template, low reasoning effort, temperature 0.1, and a 512-token cap.
Prompts use first/last-half truncation with 512 tokens reserved for generation.
Reported accuracy describes this fixed protocol.

Each context's 111-policy accuracy oracle is joined to 47 unique measured
prefill configurations. Timing uses batch size one, exactly 8,192 or 32,768
input tokens, and first-token selection on MI350X. Three warmups precede
at least ten device-event repetitions; installation and calibration are
outside the timed region. Sparse prefill uses TokenSpeed without fallback;
TTFT measures device compute through first-token selection, excluding host
tokenization and serving overhead. Peak memory is reused from the original
accuracy runs. The runtime uses PyTorch 2.13.0 with AMD ROCm\texttrademark{} 7.2, TokenSpeed
revision \texttt{0f8ed626...} with the skip-statistics patch, and Triton
\texttt{3.9.10.post20261008}. The maximum timing coefficient of variation is
3.31\% at 8K and 2.37\% at 32K, below the 5\% gate.

All eight methods complete ten seeds per context, giving 160 trajectories.
Each receives 64 evaluations, with nested checkpoints at 16, 32, and
64. \system uses GPT-4.1-mini at temperature 0.2 and deterministic exact-policy
selection, refreshing feedback every four evaluations; Matched Rules uses
the same interval and resolver. The three objectives and 10\% quality-loss
limit remain unchanged. Normalization bounds are fixed before replay and
shared across both GPT-OSS contexts: $[0,16384]$ milliseconds for each latency
objective and $[0,64]$ GiB for memory, with hypervolume reference point
$(1.1,1.1,1.1)$. These scales differ from the primary study, so regret is
compared within each experiment. The 8K and 32K objective fronts contain
three and two points, respectively. Table~\ref{tab:gptoss-details} reports
endpoint results with bootstrap intervals for coverage.

\paragraph{Fixed selection and held-out audit.}
Within each seed's validation-feasible archive, the final policy maximizes the
mean relative improvement over dense in TTFT, prefill latency, and peak memory.
Ties prefer smaller validation-quality loss, then lexicographic policy ID.
The selection rule and policy identities were fixed before held-out access.
Deduplicating the selections gives two compressed policies at 8K and one at
32K. Including a dense reference per context yields five evaluations of
403 examples each, or 2,015 saved generations. The final audit verifies
example identities, generation settings, policy mappings, and absence of
fallback, and joins the held-out records to the existing hardware measurements.
Table~\ref{tab:gptoss-heldout-details} gives the accuracy intervals. Pass/fail
uses observed accuracy, as in the primary study; the required correct counts
are at least 117 at 8K and 106 at 32K. The passing selections account for
2/10 seeds at 8K and 10/10 at 32K; repeated selections are not independent
held-out evaluations.

\subsection{Reusing One Policy Across Deployment Settings}
\label{sec:supp-universal}
We compute the cost of reusing one compression recipe across Qwen3-8B 32K,
Qwen3-8B 8K, and Llama-3-8B 8K from the three exhaustive 333-policy oracles.
A recipe fixes the quantization family, low-rank ratio, BLASST stage and target,
and layer placement while using the corresponding model-specific artifact. Of
these recipes, 66 satisfy the 10\% relative accuracy-loss limit in every
scenario. For memory first, we select the policy with the lowest mean overhead
relative to the three scenario-specific optima and break ties by worst-case
overhead and candidate ID. The resulting
FP8, zero-low-rank, 75\%-prefill-BLASST all-layer policy uses
15.8\%, 31.2\%, and 34.6\% more memory than the respective measured-oracle
optima in the Qwen 32K, Qwen 8K, and Llama 8K scenarios, for 27.2\% mean
overhead. Selecting by worst-case overhead instead
produces the same mean and maximum penalties after rounding. For quality first, the intersection of
policies satisfying both the accuracy limit and peak memory $\leq20$~GiB is
empty across the three scenarios. The audit saves the input oracles, selection
rule, selected policy ID, and unrounded measurements.

\end{document}